\documentclass[10pt,twocolumn,letterpaper]{article}

\usepackage[pagenumbers]{cvpr}

\newcommand{\method}{Spectral Tracing\xspace}
\newcommand{\abbrv}{Spectral Tracing\xspace}

\usepackage{multirow}
\usepackage{colortbl}  %
\definecolor{highpow}{RGB}{252,226,206}
\definecolor{lowpow}{RGB}{218,232,247}
\newcommand{\powtag}[2]{{\setlength{\fboxsep}{1pt}\colorbox{#1}{#2}}}
\definecolor{bestc}{HTML}{9FDCAE}
\definecolor{secondc}{HTML}{FFE58A}
\newcommand{\bestcell}[1]{\cellcolor{bestc}\textbf{#1}}
\newcommand{\secondcell}[1]{\cellcolor{secondc}\underline{#1}}
\definecolor{dropc}{HTML}{B64342}

\expandafter\def\csname ver@everyshi.sty\endcsname{}
\usepackage{tikz}  %

\newlength{\qw}

\usepackage{wrapfig}  %
\usepackage{algorithm}
\usepackage{algpseudocode}

\usepackage{titletoc}

\definecolor{cvprblue}{rgb}{0.21,0.49,0.74}
\usepackage[pagebackref,breaklinks,colorlinks,allcolors=cvprblue]{hyperref}

\title{\method for Fast Diffusion}

\author{%
Ting-Hsun Chi$^{*}$\qquad Brian Chao$^{*}$\qquad Lior Yariv\qquad Howard Xiao\qquad Gordon Wetzstein\\
Stanford University\\
{\normalsize\url{https://bchao1.github.io/spectral-tracing/}}
}

\begin{document}
\twocolumn[{%
\renewcommand\twocolumn[1][]{#1}%
\maketitle
\begin{center}
  \includegraphics[width=\textwidth]{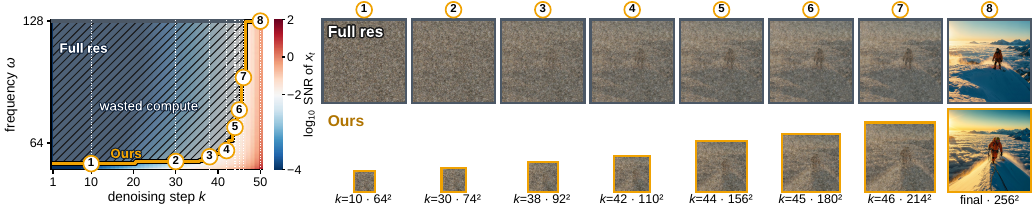}
  \captionof{figure}{\textbf{\method{} follows the spectral frontier of each sample.}
  \textit{Left}: Signal-to-noise ratio (SNR) of each spatial frequency $\omega$ of $\mathbf{x}_t$ (vertical axis) at each denoising step (horizontal axis) for one sample.
  At each step, the \textit{spectral frontier} is the highest frequency whose SNR exceeds a threshold.
  Frequencies below the frontier are signal-dominated (red), and frequencies above it are noise-dominated (blue).
  The frontier differs for each image because it depends on the content, and it is unknown before sampling.
  Full-resolution denoising spends compute on noise-dominated frequencies (hatched).
  \method instead estimates the frontier online, from the current latent at each step, and grows the latent to follow it (yellow).
  The result is a progressive resolution schedule that adapts to the content of each image.
  \textit{Right}: Decoded noisy latents $\mathbf{x}_t$ at the numbered steps, for full resolution (top) and \method (bottom). \method achieves substantial speedup over full-resolution diffusion while maintaining high image quality.}
  \label{fig:teaser}
\end{center}

\vspace{0.5em}
}]

{\renewcommand{\thefootnote}{}\footnotetext{$^{*}$Equal contribution.}}
\vspace{-5pt}
\def\endabstract{}   %
\begin{abstract}
Progressive-resolution samplers speed up diffusion models by denoising early steps at low
resolution. They work because diffusion generates images from coarse to fine in frequency, and
high frequencies stay hidden in noise until later denoising steps. However, existing samplers hand-pick a small range of stages, such as 1/4, 1/2, and
full resolution, and determine when to upsample the image based on carefully-tuned hyperparameters or statistics derived from a large dataset that are shared across all samples. Here, we introduce \textbf{\method}, a
training-free sampler that grows the latent resolution with each sample's \textit{spectral frontier}, the highest
frequency that has emerged from noise. At each step, \abbrv infers the power at the Nyquist frequency of the current latent, the highest frequency that the latent can represent. It infers this power from lower frequencies that are already clean, and grows the latent as soon as this frequency emerges from noise. The number of stages and their sizes are therefore no longer
hyperparameters, instead adaptively estimated in an online, per-sample fashion. On FLUX.2 [klein] at $2048^2$, \abbrv samples natural images
$4.7\times$ faster than
full-resolution sampling with comparable image quality, and outperforms other training-free acceleration approaches in image quality at the same speed. 
\par\end{abstract}

\section{Introduction}
\label{sec:intro}

\begin{figure*}[t]
  \centering
  \includegraphics[width=\textwidth]{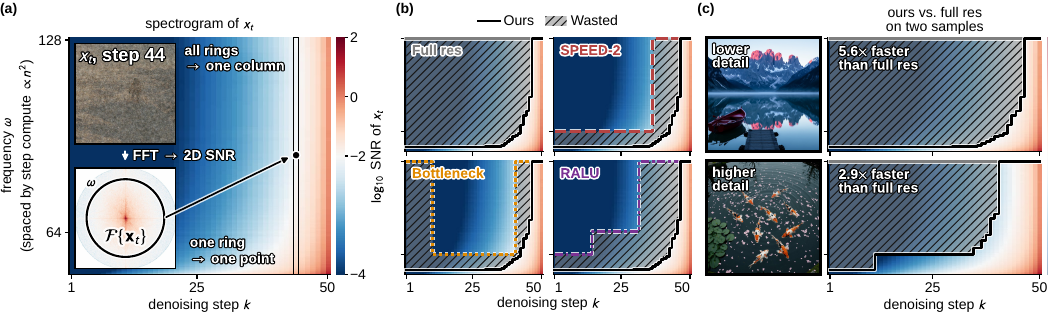}
  \caption{\textbf{Spectrogram analyses of the denoising process.}
  \textbf{(a)} In the \textit{spectrogram} of a generated sample, each vertical slice is the radial spectrum of $\mathcal{F}\{\mathbf{x}_t\}$ at denoising time $t$, and the color of each point represents the SNR of one
  radial frequency $\omega$ of $\mathbf{x}_t$.
  Full-resolution sampling wastes compute on noise-dominated frequencies (blue), motivating progressive sampling approaches.
  \textbf{(b)} Prior \textit{progressive sampling} approaches denoise latents at lower resolutions to skip noise-dominated frequencies at each step.
  Each curve is the Nyquist frequency of one method's latent at each step.
  A latent of side $n$ holds frequencies up to its Nyquist frequency $n/2$ and has $N\propto n^2$ tokens.
  The vertical axis is scaled to represent the compute of one step on that latent, so the area under a curve is the total compute.
  Prior approaches spend compute well above our method (gray hatched marks the difference), mostly on noise-dominated frequencies.
  \textbf{(c)} The spectrogram is \textit{content-dependent}. Signal-dominated frequencies emerge later for a low-detail sample (top) than for a high-detail sample (bottom).
  \method closely traces the emerging frequencies at each denoising step, so it grows the latent later for low-detail samples and earlier for high-detail ones.}
  \label{fig:pipeline}

\end{figure*}

Image and video generative models have unlocked unprecedented capabilities for creative content creation. However, growing demand for higher resolutions, faster frame rates, and longer context makes the computational cost of Diffusion Transformers (DiTs) a critical bottleneck, as this cost increases with the number of tokens processed.
The \textit{spectral autoregression} property of diffusion~\cite{dieleman2024,rissanen2023} offers a promising direction for reducing this cost. Because the spectrum of natural
images follow a power-law~\cite{field1987,ruderman1994}, low spatial frequencies
are resolved in the early denoising steps and high frequencies only in the later steps.
Progressive sampling methods turn this observation into training-free samplers~\cite{bottleneck,ralu,speed}, running the early, noise-dominated steps on a low-resolution latent and upsampling it later.

These samplers share one assumption: the resolution schedule is determined before sampling starts, either through excessive hyperparameter tuning or a dataset fit.
This assumption wastes compute in two ways. The first is \emph{where} the resolution goes. The
number of stages and their sizes, such as $1/4$, $1/2$, and $1$, are hand-picked hyperparameters.
Each $2\times$ expansion adds a full fixed range of frequencies, and most of them stay noise-dominated
for several more steps. The sampler still pays for every token in that range. More stages save compute, but each stage is another hyperparameter choice, so existing samplers stop at two or three stages.

The second is \emph{when} the resolution grows. These samplers time each expansion with tuned hyperparameters~\cite{ralu,bottleneck}
or with dataset statistics. Spectral Progressive Diffusion (SPEED)~\cite{speed}, for example, times it from the average
power $\bar P$ at the Nyquist frequency of the current latent, which is the highest frequency that the latent can represent.
SPEED fits $\bar P$ on a natural-image dataset. The spectral power $P$ at that frequency, however, varies
widely across images. The schedule is therefore mistimed in opposite
directions at the two ends. A smooth scene, such as a misty lake at dawn or a portrait against a
defocused backdrop, has little high-frequency content; its new frequencies emerge from noise late,
yet it expands at the average time and gives up speedup it could have achieved (\cref{fig:pipeline}c, top). A detailed scene, such
as a brick facade, dense foliage, or fine typography, has strong high frequencies that emerge
before the average transition, so they receive too few high-resolution steps to refine (\cref{fig:pipeline}c, bottom).

Here, we introduce \method, a training-free sampler that grows the latent with each sample's
\emph{spectral frontier}, the highest frequency that has emerged from noise
(formally defined in \cref{sec:prelim}). Our key insights are twofold. (i) The frontier of each
sample can be estimated online. The denoiser's clean estimate already resolves the low frequencies,
and spectral power is correlated across frequencies. A closed-form estimator therefore infers the
power at the Nyquist frequency of the current latent from these low frequencies. Once this power rises above the noise,
the next frequencies to emerge do not fit in the current latent, so the latent must grow. The estimator needs no extra
network evaluations and no training. It replaces the carefully-tuned hyperparameters or dataset-average spectrum of fixed schedules. (ii)
The same estimator works at any frequency, so it can test any latent size, not only the stages of a fixed resolution ladder. We can therefore grow the latent to just above the frontier, in small steps. The number of stages and their sizes become outputs of sampling, not
hyperparameters.

On FLUX.2 [klein]~\cite{flux2klein} at $2048^2$, \abbrv samples natural images $4.7\times$ faster
than full resolution with comparable image quality. It outperforms other training-free acceleration approaches in image quality
at the same speed, and the gain grows on prompts with little high-frequency content. On video, \abbrv is $1.46\times$ faster than
full resolution on the bidirectional Wan2.2-TI2V-5B~\cite{wan22} and $1.42\times$ faster on the autoregressive
Self-Forcing~\cite{huang2025selfforcing}, with comparable video quality. Combined with other acceleration
methods, it is $2.5\times$ faster than a step-distilled model alone, $2.8\times$ faster than TeaCache~\cite{liu2025teacache}
alone, and $4.0\times$ faster than SpargeAttn~\cite{zhang2025spargeattn} alone.

Specifically, our contributions include:

\begin{itemize}
    \item We identify that full-resolution denoising wastes significant compute on noise-dominated frequencies at every denoising step through spectrogram analyses (see \cref{fig:pipeline}).%
  \item We propose \abbrv, an online progressive sampling method that samples at the smallest latent that contains all signal-dominated frequencies at each step.
  \item We evaluate \abbrv on FLUX.2 [klein] Base 9B, Wan2.2-TI2V-5B, and Self-Forcing, achieving significant speedup and image quality improvements over prior diffusion acceleration approaches on image models, and on bidirectional and autoregressive video models.
\end{itemize}

\section{Related Work}
\label{sec:related}

\paragraph{Frequency-domain designs in diffusion models.}
Diffusion models resolve low frequencies before high ones~\cite{rissanen2023,dieleman2024,fourierspace},
which inspired many frequency-domain designs. Wavelet- and DCT-space diffusion models~\cite{wavediff,wavescore,dctdiff,du2026flowk}
must be trained from scratch and do not transfer to pretrained backbones~\cite{flux,flux2,esser2024sd3}.
Other works focus on loss reweighting~\cite{lwd,spectral-reg}, autoencoder regularization~\cite{diffusability}, and spectrally motivated noise schedules~\cite{beta-sampling,spectralschedule, spectralnoise}. However, all of these methods adapt to the spectrum of the image or latents to improve generation quality or training convergence, not to reduce compute. SPEED~\cite{speed} is one exception that uses a
dataset-average power spectrum to time the resolution growth of a progressive resolution diffusion sampler. However, it requires heuristically setting the number of resolution stages and what resolutions to grow to, limiting the generality of its approach.

\paragraph{Progressive sampling for diffusion models.}
Progressive sampling methods generate high-resolution images from partially- or fully-denoised low-resolution images. Training-free extrapolation methods~\cite{frecas,diffusehigh,hiwave} synthesize images beyond the model's native resolution. However, their high-resolution generation is conditioned on a fully-denoised native-resolution image, which limits
their compute savings. Progressive-resolution samplers instead grow the resolution within a single
trajectory. Some use architectures specifically trained from scratch for such progressive-resolution generation, which cannot be applied to pre-trained models~\cite{ho2022cascaded,teng2024relay,pyrflow,gu2024matryoshka,scalespace}.
Others apply training-free schedules to pretrained transformers~\cite{bottleneck,ralu,speed,fresco,jenga,jit}.
Several of them also choose per sample which tokens to upsample first~\cite{ralu,fresco,avits,jit}.
In all of these methods, however, the latent sizes (usually 1/4, 1/2, and
full resolution), the number of resolution stages, and the steps at which the resolution grows,
are global hyperparameters or dataset statistics that every sample shares. \abbrv instead estimates when and where to upsample the resolution \emph{per-sample} in an online fashion.

\paragraph{Other efficient generation methods.}
A large body of work also reduces the cost of diffusion sampling along axes other than progressive sampling.
Along the timestep axis, fast ODE solvers~\cite{song2021ddim,lu2022dpmsolver} and consistency
models~\cite{song2023consistency} reduce the number of function evaluations. Distillation methods
train a few-step student to approximate a pretrained
teacher~\cite{salimans2022progressive,luo2023lcm,pcm,dmd,dmd2,causvid}. Feature caching reuses
intermediate activations across denoising steps~\cite{ma2024deepcache,toca,freqca}. Adaptive
variants recompute them only when they predict a large change in the
output~\cite{liu2025teacache,kahatapitiya2025adacache,spectrum}. Along the spatial axis, token merging merges similar tokens using
predefined heuristics~\cite{bolya2023token,kim2024tokenfusion,lu2025toma}. Mixed-resolution
diffusion keeps fine tokens only where an importance map or the viewer's gaze needs
them~\cite{lotdiffusion,foveated, phaserope}. Sparse and linear attention mechanisms reduce the cost of
self-attention~\cite{li2025radial,xia2025trainingfree,zhan2025bidirectional,katharopoulos2020linear,wang2020linformer,choromanski2021performer,beltagy2020longformer}.
These methods reduce the number of steps or the cost of each step. \abbrv changes only when and how
far a progressive sampler grows the latent, which makes it orthogonal and complementary to
these techniques.

\section{\method}
\label{sec:method}

A progressive sampler must decide when to grow the latent and to which resolution. 
\abbrv answers both with one rule applied at every denoising step: 
\textit{grow the latent to the estimated spectral frontier}. 
\Cref{sec:prelim} sets up the notation and the problem. 
\Cref{sec:ml} estimates the final full-resolution power spectrum \textit{per sample} from the current coarse state.
\Cref{sec:tracking} uses this estimate to locate the spectral frontier and grows the latent to hold it. 
While the frontier lies inside the latent, the latent keeps its size. 

\subsection{Preliminaries}
\label{sec:prelim}

\paragraph{Flow matching.}
A flow-matching model~\cite{lipman2023flow,liu2022rectified} defines a linear path between a clean latent $\mathbf{x}_0$ and noise
$\boldsymbol{\epsilon}\sim\mathcal{N}(0,I)$:
\begin{equation}
  \mathbf{x}_t=(1-t)\mathbf{x}_0+t\boldsymbol{\epsilon},
  \qquad t\in[0,1].
  \label{eq:fm}
\end{equation}
A network $\mathbf{v}_\theta(\mathbf{x}_t,t)$ predicts the velocity $\boldsymbol{\epsilon}-\mathbf{x}_0$.
Sampling solves the ordinary differential equation $\dot{\mathbf{x}}_t=\mathbf{v}_\theta(\mathbf{x}_t,t)$
from $t=1$ to $t=0$. Recent image and video models~\cite{flux2,esser2024sd3,wan2025} run this process in
the latent space of an autoencoder with a Diffusion Transformer (DiT)~\cite{dit} as $\mathbf{v}_\theta$, where the image pixels are projected into a sequence of tokens that goes through MLP and attention layers in the DiT. The cost of each step thus grows with the number of tokens. A progressive sampler lowers this cost by running the early steps on a smaller latent, which has fewer tokens.
Below, \textit{the latent} means $\mathbf{x}_t$ at its current spatial size.

\begin{figure*}[t]
  \centering
  \includegraphics[width=\textwidth]{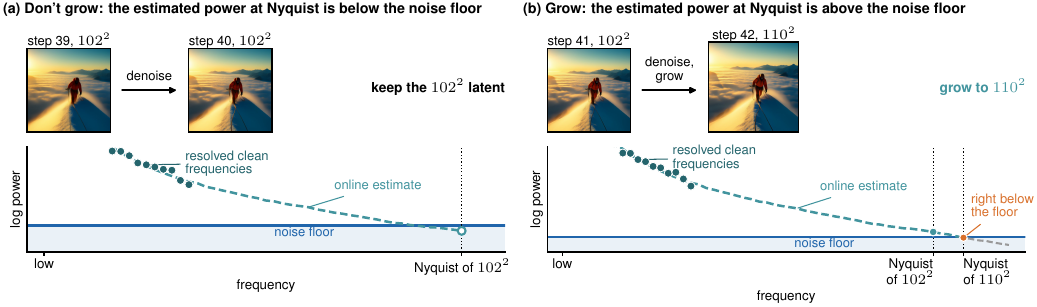}
  \caption{\textbf{Spectral Tracing at every denoising step.} At denoising timestep $t$, on a latent of side $n$,
  our online estimator (\cref{sec:ml}) measures the power of the reliable frequencies of this sample (dark teal dots, Eq.~\eqref{eq:crosspower} and ~\eqref{eq:VAEmapping}). It then extrapolates them to higher
  frequencies (dashed teal line, Eq.~\eqref{eq:MLEoperator}). The latent grows if the estimate at the Nyquist frequency $\omega_c=n/2$ is above the noise floor $F(t')$ at
  the next sampling time $t'$ (Eq.~\eqref{eq:trace}). For visualization purposes, we show the denoised estimate $\hat {\mathbf{x}}_0$ of the
  sample of \cref{fig:teaser}. Both panels use the same $102^2$ latent. (a) At step 39, the estimate at $\omega_c$
  is below the floor (hollow dot), so the sampler denoises to $t'$ at the same size. (b) At step 41, the estimate at
  $\omega_c$ is above the floor (filled dot). The new size $n'>n$ is the first one whose estimated power at its Nyquist
  frequency $n'/2$ is right below the floor (orange dot, Eq.~\eqref{eq:trace}), here $110^2$. The sampler denoises to
  $t'$ on the $102^2$ latent and then grows it to $110^2$.}%
  \label{fig:online_estimation}
  \vspace{-2mm}
\end{figure*}

\paragraph{Progressive sampling.}
The full-resolution latent has size $H\times W$ and side $N=\min(H,W)$. We index frequency $\omega$ by its radius in
cycles per image, so latents of every size share the same indices. For two latents $\mathbf f,\mathbf g$,
$\langle\mathbf f,\mathbf g\rangle_\omega$ is the mean product of their orthonormal 2D FFT coefficients over all channels
and over the ring of radius $\omega$. $P_\omega=\langle\mathbf x_0,\mathbf x_0\rangle_\omega$ is the
power of this sample's finished full-resolution latent.
A progressive sampling stage $i$ runs on a latent of scale $s_i$, with $0<s_i\leq 1$ and $s_S = 1$, and size
$(s_iH) \times(s_iW)$, for $t\in(t_i,t_{i-1}]$ with $t_0 = 1$ and $t_S = 0$.
Its side $n_i = s_i\mathrm{min}(H,W)$ sets its Nyquist frequency
$\omega_{c_i} = n_i/2 = s_i\omega_{\mathrm{max}}$, with $\omega_\mathrm{max} = \mathrm{min}(H,W)/2$. This is the highest frequency that the latent can represent. At the transition time $t_i$,
the latent grows to scale $s_{i+1}$ and the new frequencies are filled with noise. 
This costs a velocity error of at most $\delta$, a hyperparameter, while $t\geq\mathcal{T}_\delta(P_\omega)$ for every new frequency
$\omega$~\cite{speed}, where
\begin{equation}
\begin{aligned}
  \mathcal{T}_\delta(P)
  &=\left(1+\sqrt{\frac{\delta}{P(1+P-\delta)}}\right)^{-1},
  \\
  F(t)&=\mathcal T_\delta^{-1}(t).
  \label{eq:activation}
\end{aligned}
\end{equation}
$\mathcal T_\delta$ increases with power. We call $F(t)$ the \emph{noise floor}: the lowest power that has emerged from
noise at time $t$. The \emph{spectral frontier} is the highest frequency that has emerged,
\begin{equation}
  \omega^*(t)=\max\{\omega:\ P_\omega\geq F(t)\}.
  \label{eq:frontier}
\end{equation}
A progressive sampler must choose the latent sides of its stages and the times at which it changes them. Prior methods
fix both for all samples. SPEED~\cite{speed} uses the scales $(s_1,s_2,s_3)=(1/4,1/2,1)$, \ie, the sides
$N/4$, $N/2$, and $N$, and sets the times from Eq.~\eqref{eq:activation} at the dataset mean power. Bottleneck
Sampling~\cite{bottleneck} uses $(s_1,s_2,s_3)=(1,1/2,1)$: it drops to half the side after the first steps and goes back
to full resolution for the last steps. RALU~\cite{ralu} uses $(s_1,s_2,s_3)=(1/2,\,1/2^{+},\,1)$, where $1/2^{+}$ is a
mixed-resolution latent. In this middle stage, only the tokens at detected edges, $30\%$ of the latent, run at scale $1$. These methods also set a step count and a timestep shift for each stage, and
set a fixed re-noise level at each change of latent size. RALU adds an edge detector and the fraction of upsampled tokens. Each
method thus has ten or more hyperparameters, set by hand for each model and resolution. In contrast, \abbrv eliminates all these additional hyperparameters, and chooses the sides and the
times online for each sample, from its estimated spectral frontier.

\subsection{Power Estimation}
\label{sec:ml}

The spectral frontier (Eq.~\eqref{eq:frontier}) depends on the power $P_\omega$ of the final full-resolution sample, which is not observable from the current low-resolution latent during denoising. A latent of side length $n$ represents frequencies only up to its Nyquist frequency $\omega_c=n/2$, and locating the frontier requires $P_\omega$ at $\omega_c$ and above (\cref{sec:tracking}). We estimate it online in two steps: measuring reliable power on the low-resolution latent and inferring the power at the target frequencies using cross-frequency correlations, as illustrated in \cref{fig:online_estimation}.

\paragraph{Reliable power observations.}
Directly measuring the power at the Nyquist frequency $\omega_c$ of the current latent is unreliable before the transition, 
as this frequency remains noise-dominated and its estimate fluctuates strongly. 
Instead, we infer its power from lower-frequency rings $\mathcal W_n$ whose signals have 
already emerged above the noise floor, providing more stable observations. 
At each denoising step, we obtain a clean estimate $\hat{\mathbf{x}}_0(t)$ and compute the cross-power $C_{\omega}(t)$:
\begin{equation}
\hat{\mathbf{x}}_{0}(t)=\mathbf{x}_{t}-t\mathbf{v}\theta(\mathbf{x}_{t},t),
\qquad
C_{\omega}(t)=\frac{\operatorname{Re}\langle\mathbf{x}_{t},\hat{\mathbf{x}}_{0}(t)\rangle_\omega}{1-t}.
\label{eq:crosspower}
\end{equation}
Unlike the power of $\hat{\mathbf{x}}_0(t)$, which is biased downward, the cross-power provides an unbiased estimate of the clean spectral power on the low-resolution latent in expectation. 

Although $C_\omega(t)$ estimates the power of the low-resolution latent, estimating the spectral frontier requires the power of the final full-resolution sample. For each reliable frequency $\omega\in\mathcal W_n$, we use a calibrated affine VAE map at resolution scale $s$ to transform the observed low-resolution log-power into an estimate of the full-resolution log-power:
\begin{equation}
\widehat{\log P}_\omega
=\mathcal M_s(\log C_{\omega}(t)).
\label{eq:VAEmapping}
\end{equation}
 This mapping allows the low-resolution measurements to provide information about the sample-specific full-resolution spectrum.
\begin{figure*}[t]
  \centering
  \includegraphics[width=\textwidth]{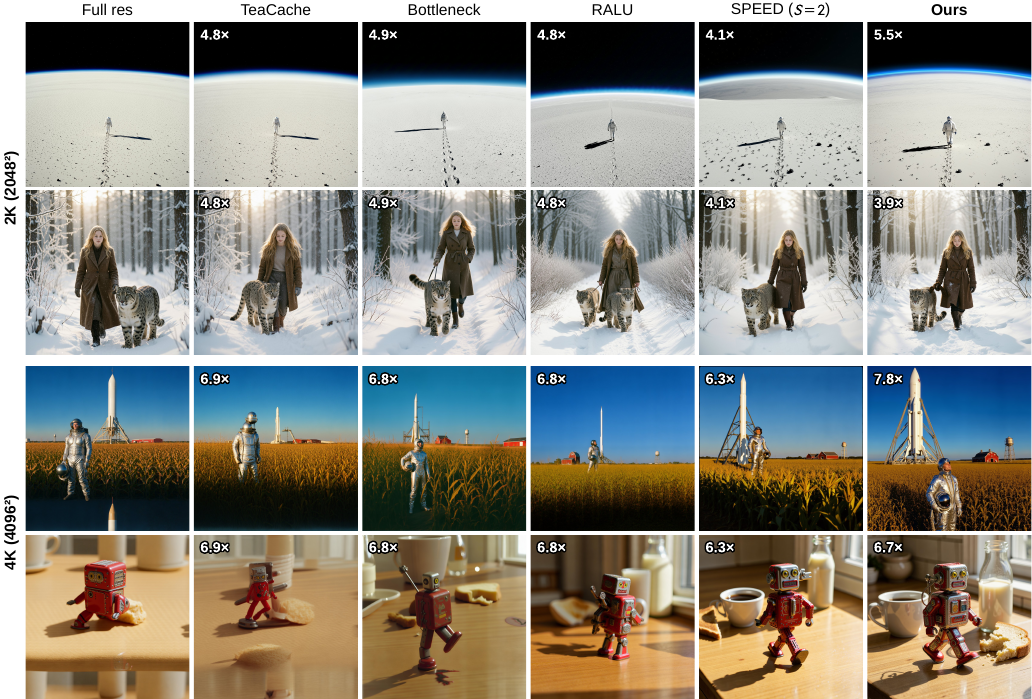}
  \caption{\textbf{Image generation qualitative baseline comparisons.} Qualitative comparison of full-resolution sampling, TeaCache~\cite{liu2025teacache},
  Bottleneck Sampling~\cite{bottleneck}, RALU~\cite{ralu}, two-stage SPEED~\cite{speed}, and \abbrv at $2048^2$ (top two rows) and
  $4096^2$ (bottom two rows). Every baseline is time-matched to \abbrv: its setting gives the same mean wall time as \abbrv over
  the prompt set, so on a single prompt \abbrv can be faster or slower than a baseline. All methods use the same prompt and initial noise in
  each row. Numbers are each image's wall-time speedup over full resolution at the same resolution. Spectral Tracing achieves significant speedup over full-resolution generation while attaining similar image quality. The speedup is also adaptive based on the content of the image: at each resolution, the low-detail image (upper row) gets more speedup than the high-detail image (lower row).}
  \label{fig:qual}
\end{figure*}
\begin{table*}[t]
  \centering
  \setlength{\tabcolsep}{2pt}
  \resizebox{\textwidth}{!}{%
  \begin{tabular}{cl cccccccc cccccccc cccccccc}
    \toprule
    && \multicolumn{8}{c}{All prompts}
    & \multicolumn{8}{c}{\cellcolor{highpow}Top 5\% power}
    & \multicolumn{8}{c}{\cellcolor{lowpow}Bottom 5\% power} \\
    \cmidrule(lr){3-10} \cmidrule(lr){11-18} \cmidrule(lr){19-26}
    & Method
    & IR$\uparrow$ & H2.1$\uparrow$ & Aes.$\uparrow$ & CQA$\uparrow$ & CQA+$\uparrow$ & TOPIQ$\uparrow$ & NIQE$\downarrow$ & Spd.$\uparrow$
    & IR$\uparrow$ & H2.1$\uparrow$ & Aes.$\uparrow$ & CQA$\uparrow$ & CQA+$\uparrow$ & TOPIQ$\uparrow$ & NIQE$\downarrow$ & Spd.$\uparrow$
    & IR$\uparrow$ & H2.1$\uparrow$ & Aes.$\uparrow$ & CQA$\uparrow$ & CQA+$\uparrow$ & TOPIQ$\uparrow$ & NIQE$\downarrow$ & Spd.$\uparrow$ \\
    \midrule
    \multirow{9}{*}{\rotatebox[origin=c]{90}{$2048^2$}} & Full res
    & 0.88 & 27.19 & 5.44 & 0.60 & 0.63 & 0.49 & 4.61 & 1.00$\times$
    & 0.77 & 27.55 & 5.44 & 0.63 & 0.68 & 0.53 & 3.78 & 1.00$\times$
    & 0.85 & 26.64 & 5.30 & 0.62 & 0.56 & 0.44 & 7.07 & 1.00$\times$ \\
    \cmidrule(l){2-26}
     & SPEED~\cite{speed} ($S{=}2$), default
    & \secondcell{0.90} & \secondcell{27.46} & 5.47 & 0.64 & \secondcell{0.65} & 0.54 & 4.54 & 2.45$\times$
    & \secondcell{0.77} & \secondcell{27.60} & 5.47 & 0.68 & 0.70 & 0.60 & 3.41 & 2.44$\times$
    & 0.93 & 27.21 & \bestcell{5.33} & 0.65 & \secondcell{0.59} & 0.48 & 6.98 & 2.45$\times$ \\
     & SPEED~\cite{speed} ($S{=}3$), default
    & 0.89 & 27.40 & 5.49 & \secondcell{0.65} & 0.67 & \secondcell{0.56} & 4.13 & 2.88$\times$
    & 0.70 & 27.22 & 5.48 & \secondcell{0.70} & \secondcell{0.72} & \secondcell{0.63} & 3.27 & 2.86$\times$
    & \bestcell{0.96} & \secondcell{27.34} & \bestcell{5.33} & 0.65 & 0.60 & \secondcell{0.50} & 6.87 & 2.87$\times$ \\
    \cmidrule(l){2-26}
     & SPEED~\cite{speed} ($S{=}2$), time-matched
    & 0.88 & 27.29 & 5.44 & 0.64 & \secondcell{0.65} & 0.55 & 4.21 & 4.10$\times$
    & \bestcell{0.78} & 27.59 & 5.44 & 0.68 & 0.69 & 0.61 & 3.22 & 4.08$\times$
    & 0.91 & 26.97 & 5.29 & 0.65 & 0.58 & 0.49 & 6.79 & 4.09$\times$ \\
     & SPEED~\cite{speed} ($S{=}3$), time-matched
    & \secondcell{0.90} & 27.37 & \secondcell{5.48} & 0.66 & 0.67 & 0.58 & \bestcell{3.97} & 4.79$\times$
    & 0.75 & 27.37 & \secondcell{5.50} & \secondcell{0.70} & \secondcell{0.72} & 0.64 & \bestcell{3.10} & 4.71$\times$
    & \secondcell{0.95} & \bestcell{27.35} & \secondcell{5.32} & 0.65 & 0.60 & 0.52 & \secondcell{6.61} & 4.75$\times$ \\
     & TeaCache~\cite{liu2025teacache}, time-matched
    & 0.79 & 26.11 & 5.38 & 0.58 & 0.60 & 0.47 & 4.77 & 4.77$\times$
    & 0.65 & 26.41 & 5.37 & 0.60 & 0.64 & 0.51 & 3.80 & 4.76$\times$
    & 0.74 & 25.63 & 5.25 & 0.61 & 0.54 & 0.41 & 7.43 & 4.77$\times$ \\
     & Bottleneck~\cite{bottleneck}, time-matched
    & 0.61 & 25.14 & 5.42 & 0.56 & 0.55 & 0.44 & 6.35 & 4.85$\times$
    & 0.44 & 24.99 & 5.41 & 0.56 & 0.57 & 0.47 & 5.20 & 4.85$\times$
    & 0.67 & 25.11 & 5.25 & 0.61 & 0.53 & 0.42 & 8.81 & 4.86$\times$ \\
     & RALU~\cite{ralu}, time-matched
    & 0.58 & 25.19 & 5.40 & 0.58 & 0.60 & 0.50 & 4.77 & 4.74$\times$
    & 0.31 & 24.73 & 5.41 & 0.64 & 0.67 & 0.59 & 3.72 & 4.64$\times$
    & 0.65 & 25.29 & 5.24 & \secondcell{0.62} & 0.54 & 0.44 & 7.55 & 4.68$\times$ \\
    \cmidrule(l){2-26}
     & \textbf{\abbrv}
    & \bestcell{0.91} & \bestcell{27.49} & \bestcell{5.49} & \bestcell{0.66} & \bestcell{0.67} & \bestcell{0.58} & \secondcell{3.98} & 4.73$\times$
    & \secondcell{0.77} & \bestcell{27.75} & \bestcell{5.51} & \bestcell{0.71} & \bestcell{0.73} & \bestcell{0.64} & \secondcell{3.12} & 3.94$\times$
    & 0.91 & 27.00 & \secondcell{5.32} & \bestcell{0.65} & \bestcell{0.60} & \bestcell{0.52} & \bestcell{6.32} & 5.45$\times$ \\
    \bottomrule
  \end{tabular}}
  \caption{\textbf{Image generation quantitative baseline comparisons.} Comparison with training-free acceleration baselines on 1{,}000-prompt subsets of the 20{,}000
  Aesthetic-Train-V2 prompts~\cite{zhang2025diffusion4k,zhang2025uhr} (\cref{sec:exp_setup}) at
  $2048^2$, for all prompts and for the highest- (\powtag{highpow}{top}) and
  lowest-power (\powtag{lowpow}{bottom}) 5\% of prompts, ranked by the average spectral power of the generated image. All time-matched rows are speed-matched to \abbrv. SPEED with $S{=}2$ cannot reach this speed, so its time-matched row uses its fastest setting. The other SPEED rows use the default setting of SPEED.
  $S$ is SPEED's number of resolution stages. IR: ImageReward; H2.1: HPSv2.1 ($\times100$); Aes.: LAION aesthetic score;
  CQA/CQA+: CLIP-IQA/CLIP-IQA+; Spd.: wall-clock speedup relative to full-resolution sampling at the same resolution.
  \powtag{bestc}{\textbf{Green}}: best; \powtag{secondc}{\underline{yellow}}: second best among the accelerated methods. Spectral Tracing achieves significant speedup over full-resolution generation and SPEED at its default setting. At time-matched settings, it achieves much higher image quality than the other baselines and is on par with SPEED.} 
  \label{tab:main}
\end{table*}

\paragraph{Power inference at the target frequencies.}
To infer the unobserved power at a target frequency $\omega_{\mathrm{t}}$, we model cross-frequency correlations in the full-resolution log-power spectrum using a covariance kernel $K_{\omega\omega'}$. Given the observed log-power estimates, we infer the mean $\mu$ and
standard deviation $\eta$ at $\omega_{\mathrm{t}}$ via maximum likelihood.
Approximating the target log-power distribution as
$\log P_{\omega_{\mathrm{t}}}\sim\mathcal N(\mu,\eta^2)$,
we estimate the power using the mode of the corresponding lognormal
distribution:
\begin{equation}
\begin{aligned}
(\mu,\eta)
&=\operatorname{MLE}_{\omega_{\mathrm{t}}}
\left(
\{\widehat{\log P}_\omega\}_{\omega\in\mathcal W_n},
K\right),\\
\widehat P_{\omega_{\mathrm{t}}}(t)
&=\exp(\mu-\eta^2).
\end{aligned}
\label{eq:MLEoperator}
\end{equation}
The full estimator is detailed
in the supplement.

\subsection{Growing to the Estimated Frontier}
\label{sec:tracking}

The ideal latent size for the next sampling time $t'$ is the smallest one that holds every frequency that has emerged by
$t'$, i.e., whose Nyquist frequency lies just past the spectral frontier $\omega^*(t')$ (Eq.~\eqref{eq:frontier}). A
smaller latent discards emerged signal, and a larger one spends compute on frequencies that are still noise. If the
frontier is still below the current Nyquist $\omega_c$, the current latent already suffices and no transition is needed. A single rule,
growing the latent to the frontier, decides when the latent grows and to which size.

At the denoising timestep $t$, we replace the true power in Eq.~\eqref{eq:frontier} by its estimate and grow
the latent so that its Nyquist frequency sits just past the estimated frontier in the next timestep $t'$. We test the Nyquist ring $m/2$ of each
latent side $m=n,n+\Delta,\dots,N$ in increasing order, starting with the current side, and take the first one whose
estimated power is still below the floor,
\begin{equation}
  n'=\min\Big\{m\geq n:\ \widehat P_{m/2}(t)<F(t')\Big\},
  \label{eq:trace}
\end{equation}
or $N$ if there is none. The step $\Delta$ is the smallest side change that the backbone's tokenizer accepts. If the
current Nyquist power is below the floor, $\widehat P_{\omega_c}(t)<F(t')$, then $n'=n$ and the latent is kept at its current resolution in the next denoising step. 
Otherwise, the latent expands to $n'$ by a factor of $n'/n$ in the next denoising step $t'$, following spectral noise expansion in SPEED~\cite{speed}, which is detailed in the supplement. 
This procedure uses observations already available at time $t$ and requires
no additional model evaluations, and is a plug-and-play operation in any pretrained diffusion model. We perform power estimation and the aforemetioned latent growing rule at every denoising step, while keeping the noise schedule and denoising process unchanged.

\section{Experiments}
\label{sec:exp}

\subsection{Experimental Setup}
\label{sec:exp_setup}

\noindent\textbf{Data.}
For images, we use the captions of Aesthetic-Train-V2~\cite{zhang2025diffusion4k,zhang2025uhr}, a set of
105{,}288 captioned high-resolution images. We fit the statistics of \abbrv (\cref{sec:ml}) and the average
spectrum of SPEED on 600 generations from these captions. We then sample 20{,}000 test prompts from the
remaining captions. For videos, we use the first 200 prompts of
MovieGenBench~\cite{polyak2024moviegen}, with one video per prompt. We calibrate on 400 videos of the VChitect-T2V-Dataverse~\cite{fan2025vchitect} dataset.

\noindent\textbf{Baselines.}
For images, we compare with three training-free progressive-resolution samplers, RALU~\cite{ralu},
Bottleneck Sampling~\cite{bottleneck}, and SPEED~\cite{speed}, and with a feature-caching method
TeaCache~\cite{liu2025teacache}. SPEED runs at its default setting with
$S{=}2$ or $S{=}3$ stages. RALU, Bottleneck Sampling, and TeaCache keep their published stages and
hyperparameters. For every baseline, we tune one setting until its speed matches \abbrv,
and compare image quality at that speed. For videos, we compare with full-resolution generation.

\noindent\textbf{Metrics.}
We measure prompt alignment and human preference with ImageReward~\cite{imagereward},
HPSv2.1~\cite{wu2023hpsv2}, and the LAION aesthetic score~\cite{schuhmann2022laion5b}. We measure perceptual quality without a
reference with CLIP-IQA and CLIP-IQA+~\cite{wang2023clipiqa}, TOPIQ~\cite{chen2024topiq}, and
NIQE~\cite{mittal2013niqe}. Speedup is end-to-end wall-clock time relative to full-resolution sampling.

\subsection{Implementation Details}
\label{sec:exp_impl}
\begin{figure}[t]
  \centering
  \includegraphics[width=\linewidth]{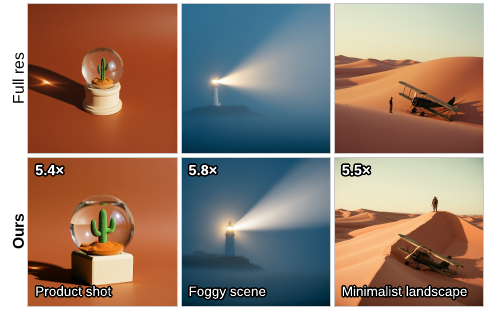}
  \caption{\textbf{Qualitative results on low-power images.} Full-resolution sampling (top) and \abbrv (bottom) at
  $2048^2$ on three common image classes, with the same prompt and initial noise. In each image, smooth content fills
  most of the frame, such as a plain backdrop, fog, or open sand. This content carries little power at high
  frequencies, so these frequencies emerge from noise late. \abbrv measures this during sampling and stays on the
  low-resolution latent longer. Numbers are each image's
  wall-clock speedup over full resolution, against $4.73\times$ on average in \cref{tab:main}.}
  \label{fig:qual_datasets}
\end{figure}

For images, we use the base model of FLUX.2 [klein] 9B~\cite{flux2klein}, a 9-billion-parameter
rectified-flow transformer trained without step or guidance distillation. We compute all quantitative image
results at $2048^2$, the native resolution of FLUX.2 [klein]. The supplement gives the same comparison
at $1024^2$, and \cref{fig:qual} also shows generations at $4096^2$. \abbrv starts from
a $64^2$ latent ($32^2$ at $1024^2$) and grows it by $\Delta=2$, up to full resolution. For videos, we use
the bidirectional Wan2.2-TI2V-5B~\cite{wan2025,wan22} and Self-Forcing~\cite{huang2025selfforcing}, an
autoregressive model distilled from Wan2.1-T2V-1.3B~\cite{wan2025}. We
measure all wall-clock times on NVIDIA B200 GPUs. The supplement gives each method's latent sizes and settings, and more results.

\begin{figure*}[t]
  \centering
  \includegraphics[width=\textwidth]{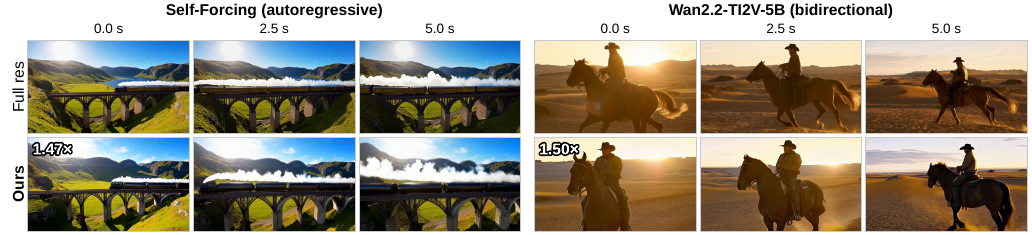}
  \caption{\textbf{Video generation qualitative comparisons.} Full-resolution sampling (top) and \abbrv (bottom) with
  the same prompt and noise. Left: the autoregressive Self-Forcing~\cite{huang2025selfforcing} at 720p. Right:
  the bidirectional Wan2.2-TI2V-5B~\cite{wan2025,wan22} at 704p. Both clips come from the runs of \cref{tab:video}.
  Columns are frames at 0, 2.5, and 5\,s. The number on our first frame is the wall-clock speedup of that clip over
  full resolution. Spectral Tracing achieves video quality comparable to full-resolution generation while achieving substantial speedup.}
  \label{fig:qual_video}
\end{figure*}

\subsection{Image Generation Results}

\noindent\textbf{Baseline Comparisons.}
We evaluate on 1{,}000 random test prompts (\cref{sec:exp_setup}). We also evaluate on the 1{,}000 prompts with
the highest and the lowest power (top and bottom 5\%), where a fixed schedule is most mistimed.
\Cref{tab:main,fig:qual} compare \abbrv with the baselines. On all prompts, \abbrv is $4.73\times$ faster than
full resolution with comparable image quality. At the same speed as \abbrv, TeaCache, Bottleneck Sampling, and RALU lose
much image quality, and SPEED is on par with \abbrv. At the default setting, SPEED is $0.6\times$ slower than \abbrv. On the bottom 5\%, \abbrv is the fastest method at $5.45\times$ speedup compared to full-resolution with
comparable image quality. \Cref{fig:qual_datasets} shows three classes of such low-power images. On the top 5\%, high frequencies emerge earlier, so
\abbrv grows the latent earlier and is $3.94\times$ faster than full-resolution, demonstrating that the speedup of our method is content dependent .

\subsection{Video Generation Results}
\label{sec:exp_video}

\begin{table}[t]
  \centering
  \small
  \setlength{\tabcolsep}{3pt}
  \resizebox{\linewidth}{!}{%
  \begin{tabular}{cl ccccc c}
    \toprule
    & & \multicolumn{3}{c}{Image quality} & \multicolumn{2}{c}{Motion} & \\
    \cmidrule(lr){3-5} \cmidrule(lr){6-7}
    & Method & VQ$\uparrow$ & DOVER$\uparrow$ & Img.$\uparrow$ & MQ$\uparrow$ & Dyn.$\uparrow$ & Spd.$\uparrow$ \\
    \midrule
    \multirow{2}{*}{\rotatebox[origin=c]{90}{\scriptsize\shortstack{Wan2.2\\704p}}}
    & Full res & $-$0.199 & 0.658 & 67.59 & 0.104 & 0.595 & 1.00$\times$ \\
    \cmidrule(l){2-8}
    & \textbf{\abbrv} & \bestcell{$-$0.094} & 0.638 & \bestcell{68.45} & \bestcell{0.228} & \bestcell{0.705} & 1.46$\times$ \\
    \midrule
    \multirow{2}{*}{\rotatebox[origin=c]{90}{\scriptsize\shortstack{SF\\720p}}}
    & Full res & $-$0.163 & 0.673 & 69.99 & $-$0.147 & 0.645 & 1.00$\times$ \\
    \cmidrule(l){2-8}
    & \textbf{\abbrv} & \bestcell{$-$0.126} & 0.666 & 69.17 & $-$0.268 & \bestcell{0.685} & 1.42$\times$ \\
    \bottomrule
  \end{tabular}}
  \caption{\textbf{Video generation quantitative comparisons.} Comparison with full-resolution sampling
  on 200 MovieGenBench prompts~\cite{polyak2024moviegen} at about 720p, for the bidirectional
  Wan2.2-TI2V-5B~\cite{wan2025,wan22} and the autoregressive, step-distilled Self-Forcing
  (SF)~\cite{huang2025selfforcing}.
  Image quality: VideoAlign visual quality (VQ)~\cite{liu2025videoalign}, DOVER~\cite{wu2023dover}, and VBench
  imaging quality (Img.)~\cite{huang2024vbench}. Motion: VideoAlign motion quality (MQ) and VBench dynamic
  degree (Dyn.). \colorbox{bestc}{Green}: \abbrv is better than full-resolution.
  Spd.: wall-clock speedup relative to full-resolution sampling.}
  \label{tab:video}
  \vspace{-2mm}
\end{table}

We also apply \abbrv to video generation. \abbrv grows only the spatial size of the latent and keeps
the number of frames fixed. \Cref{tab:video,fig:qual_video} compare \abbrv with full-resolution sampling at about
720p, on a bidirectional model and an autoregressive, step-distilled model.

\noindent\textbf{Bidirectional model.}
Wan2.2-TI2V-5B~\cite{wan2025,wan22} denoises all frames of a clip jointly with bidirectional attention. At its
native resolution of $704{\times}1280$, \abbrv is $1.46\times$ faster than full resolution while achieving similar video quality. At $2\times$ the native resolution, it is $1.90\times$ faster (supplement). All videos are on the supplemental website.%

\noindent\textbf{Autoregressive distilled model.}
Self-Forcing~\cite{huang2025selfforcing} generates a video chunk by chunk with causal attention over earlier
frames, with 4 denoising steps per chunk. At 720p, \abbrv is $1.42\times$ faster than full resolution with
comparable video quality. The video speedups are smaller than the image speedups for two reasons. First, video models
compose poorly far below their training resolution, so the latent grows only $1.5\times$ per side ($4\times$ for
images). Second, the Wan2.2 VAE leaves only $22{\times}40$ tokens per frame.

\subsection{Ablation Studies}
\label{sec:exp_ablation}
\Cref{tab:ablation_predictor} removes one component of \abbrv at a time, on the 1{,}000 random prompts of
\cref{tab:main} at $2048^2$. The first two rows test the two models of online estimation (\cref{sec:ml}).
Without the coarse-to-full VAE map, the sampler uses the power of the low-resolution latent as full-resolution power. With
boundary power only, it reads the Nyquist power from the outermost ring of the current latent and skips the
inference from the resolved low frequencies. In both cases, the estimate is too low or too
noisy, so the latent grows too late and the image quality drops significantly.
The last row replaces the per-sample power spectrum with the mean spectrum computed over the evaluated samples, and derives one schedule shared by all prompts. This fixed schedule matches \abbrv’s average number of resolution stages and runs at comparable wall-clock time but has significantly worse quality. These results support our design of the online, per-sample spectral power estimation procedure.

\begin{table}[t]
  \centering
  \scriptsize   %
  \setlength{\tabcolsep}{1pt}   %
  \begin{tabular*}{\linewidth}{@{\extracolsep{\fill}}l cccc@{}}
    \toprule
    Variant & IR$\uparrow$ & H2.1$\uparrow$ & CQA$\uparrow$ & CQA+$\uparrow$ \\
    \midrule
    \textbf{\abbrv} (full)
    & \bestcell{0.905} & \bestcell{27.49} & \bestcell{0.664} & \bestcell{0.672} \\
    \midrule
    \quad No coarse-to-full VAE map (w/o Eq.~\eqref{eq:VAEmapping})
    & 0.826 & 26.70 & 0.650 & 0.660 \\
    \quad Directly measuring power at Nyquist (w/o Eq.~\eqref{eq:MLEoperator})
    & 0.861 & 27.08 & 0.658 & 0.667 \\
    \midrule
    \quad Dataset-average spectrum (no per-sample timing)
    & 0.891 & 27.31 & 0.661 & 0.663 \\
    \bottomrule
  \end{tabular*}
  \caption{\textbf{Ablation study on \abbrv.} Each row removes one component of \abbrv (\cref{tab:main} random set, $2048^2$). \colorbox{bestc}{Green}: the best mean. Every drop is significant
  except IR in the last row.}
  \label{tab:ablation_predictor}
  \vspace{-2mm}
\end{table}

\subsection{Combining with Other Acceleration Methods}
\label{sec:exp_combine}

\begin{figure}[tb]
  \centering
  \includegraphics[width=\linewidth]{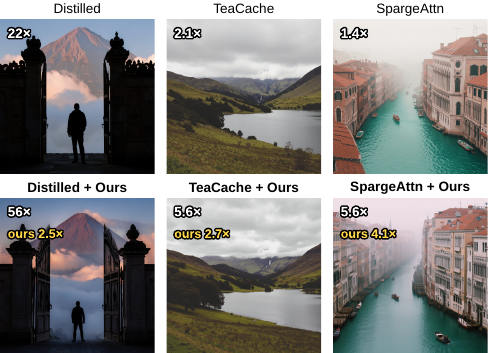}
  \caption{\textbf{\abbrv combined with other acceleration methods} at $2048^2$. Top: each method alone. Bottom: with
  \abbrv. Left to right: the 4-step distilled FLUX.2 [klein] 9B~\cite{flux2klein}, TeaCache~\cite{liu2025teacache}, and
  SpargeAttn~\cite{zhang2025spargeattn}. White: speedup over full resolution. Yellow: extra speedup from \abbrv.}
  \label{fig:compose}
  \vspace{-2mm}
\end{figure}

\abbrv lowers the cost of each step. For other diffusion acceleration approaches, step distillation reduces the number of steps, feature caching reuses
features across steps, and sparse attention skips blocks of the attention map. These axes are complementary, so we
apply \abbrv on top of each method at $2048^2$ without changing it (\cref{fig:compose}). With comparable image quality, each
combination is faster than the method alone: $2.5\times$ for the 4-step distilled FLUX.2 [klein]
9B~\cite{flux2klein}, $2.8\times$ for TeaCache, and $4.0\times$ for SpargeAttn~\cite{zhang2025spargeattn}.

\section{Discussion}
\label{sec:discussion}

\noindent\textbf{Limitations and Future Work.}
\abbrv models only spatial frequencies. Temporal frequencies in video follow very different
statistics, and tracing a frontier across space and time is a natural direction for video. More broadly, the spectral frontier measures how much of each sample's signal the model has already decided.
It could also vary across the image. Spatially adaptive samplers already change the token density per
region~\cite{foveated,lotdiffusion,ralu,fresco}, and a frontier per region could set this density online. The same
idea applies to any continuous diffusion model whose data has a decaying spectrum. Waveform audio
models~\cite{kong2021diffwave,zhou2026wavflow} could grow the sample rate, and continuous diffusion language
models~\cite{hu2026elf,yang2026replaid} could grow the sequence length.

\noindent\textbf{Conclusion.}
In this work, we introduce \method, a training-free sampler that progressively grows the resolution of each sample throughout the denoising process. We identify that full-resolution denoising wastes compute on noise-dominated frequencies, and design an online estimator to determine the smallest latent required at each denoising step for each sample. We validate \abbrv extensively on image and video diffusion models. Across both, it
speeds up sampling while matching the quality of full-resolution sampling.

{
    \small
    \bibliographystyle{ieeenat_fullname}
    \bibliography{main}
}

\clearpage

\clearpage
\onecolumn
{\centering\Large\textbf{\thetitle}\\\vspace{0.5em}Supplementary Material\\\vspace{1.0em}\par}
\appendix

\setcounter{figure}{0}
\setcounter{table}{0}
\setcounter{equation}{0}
\renewcommand{\thefigure}{S\arabic{figure}}
\renewcommand{\thetable}{S\arabic{table}}
\renewcommand{\theequation}{S\arabic{equation}}
\renewcommand{\theHfigure}{S\arabic{figure}}
\renewcommand{\theHtable}{S\arabic{table}}
\renewcommand{\theHequation}{S\arabic{equation}}

This supplement gives the details and extended results that do not fit in the main paper.
\Cref{sec:supp_setup} describes the experimental setup, and \cref{sec:supp_impl} describes the
implementation. \Cref{sec:supp_image,sec:supp_video} give extended image and video generation results.

\startcontents[supp]
\vspace{0.5em}
\noindent{\large\bfseries Contents}\par\vspace{0.3em}
\printcontents[supp]{}{1}{\setcounter{tocdepth}{2}}

\clearpage  %
\section{Additional Experimental Setup Details}
\label{sec:supp_setup}

\subsection{Models}
\label{sec:supp_models}

We evaluate \abbrv on one image model and two video models. For images, we use
FLUX.2 [klein] Base 9B~\cite{flux2klein}. For video, we use the bidirectional
Wan2.2-TI2V-5B~\cite{wan2025,wan22}, which denoises all frames of a clip jointly. We also use the
autoregressive Self-Forcing~\cite{huang2025selfforcing}. It distills Wan2.1-T2V-1.3B~\cite{wan2025}
into a causal 4-step sampler, which generates the video in blocks of 3 latent frames.
\Cref{sec:supp_sampler} lists the sampler settings of every model.

\subsection{Sampler Settings}
\label{sec:supp_sampler}
\label{sec:supp_impl_video}  %

\Cref{tab:supp_models} lists the sampler settings of each model. All methods of one model share these
settings and the text embeddings. Each transformer packs $2{\times}2$ latents into one
token, so the smallest side change that keeps whole tokens and adds one frequency ring is
$\Delta=2$ latents. FLUX.2 [klein] and Self-Forcing have VAEs that downsample by
$8\times$, and Wan2.2-TI2V-5B has VAE that downsamples by $16\times$. For FLUX.2 [klein], \abbrv starts from the $32^2$ latent
($256^2$ pixels) at $1024^2$ and from the $64^2$ latent ($512^2$ pixels) at $2048^2$, and ends on the full-resolution latent, $128^2$ at $1024^2$ and $256^2$ at
$2048^2$. For Wan2.2-TI2V-5B, it starts from $30{\times}54$ ($480{\times}864$) and ends on $44{\times}80$ at
$704{\times}1280$, and starts from $44{\times}80$ ($704{\times}1280$) and ends on $90{\times}160$ at
$1440{\times}2560$. For Self-Forcing, it starts each block from $60{\times}104$
($480{\times}832$) ends on $90{\times}156$ at $720{\times}1248$ and on $136{\times}234$ at
$1088{\times}1872$.

\begin{table}[h]  %
  \centering
  \small
  \begin{tabular*}{\textwidth}{@{\extracolsep{\fill}}lccccc@{}}
    \toprule
    Model & VAE & Steps & CFG & Output & $\Delta$ \\
    \midrule
    FLUX.2 [klein] Base 9B~\cite{flux2klein} & $8\times$, 32 ch & 50 & 4.0 & $1024^2$ & 2 (16\,px) \\
     & & & & $2048^2$ & 2 (16\,px) \\
    \midrule
    Wan2.2-TI2V-5B~\cite{wan2025,wan22} & $16\times$, 48 ch & 50 & 5.0 & $704{\times}1280$, 121 fr. & 2 (32\,px) \\
     & & & & $1440{\times}2560$, 121 fr. & 2 (32\,px) \\
    \midrule
    Self-Forcing~\cite{huang2025selfforcing} & $8\times$, 16 ch & 4 per chunk & -- & $720{\times}1248$, 81 fr. & 2 (16\,px) \\
     & & & & $1088{\times}1872$, 81 fr. & 2 (16\,px) \\
    \bottomrule
  \end{tabular*}
  \caption{\textbf{Sampler settings.} VAE: spatial downsampling and latent channels; every transformer packs
  $2{\times}2$ latents into one token. CFG: classifier-free guidance~\cite{ho2022cfg} scale; Self-Forcing is
  step-distilled and samples without guidance. $\Delta$: step between tested latent sides, in latents (pixels). }
  \label{tab:supp_models}
\end{table}

\subsection{Datasets and Prompt Sets}
\label{sec:supp_data}

\noindent\textbf{Aesthetic-Train-V2.}
We use the Aesthetic-Train-V2 images and captions~\cite{zhang2025diffusion4k} for the model statistics
and the main evaluation. 
The statistics of \abbrv come from 600 generations of
FLUX.2 [klein] Base 9B from Aesthetic-Train-V2 captions, the same 600 at both resolutions. We remove the samples used for this calibration, and sample the 20{,}000 test prompts
at random from the remaining captions, with a fixed seed per prompt.

\noindent\textbf{Video prompts.}
For both Self-Forcing~\cite{huang2025selfforcing} and Wan2.2-TI2V-5B~\cite{wan2025,wan22}, we test on the
first 200 prompts of the extended MovieGenBench prompt set~\cite{polyak2024moviegen}, with one video per
prompt. All rows of a comparison use the same prompts and seed. The statistics of
\abbrv come from full-resolution generations from 400 captions of the VChitect-T2V-Dataverse~\cite{fan2025vchitect}, disjoint from the test
prompts.

\subsection{Baseline Configurations}
\label{sec:supp_baselines}

We keep the hyperparameters that the authors of each baseline publish, and we scale one knob until its
mean wall time matches that of \abbrv. \Cref{tab:supp_baselines} lists the matched values.

\noindent\textbf{RALU.}
We scale the total number of steps and keep RALU's 5:6:7 ratio across its three stages, allowing
one step of rounding per stage. All other hyperparameters, including the upsampling ratio and the
noise--timestep rescheduling, are those of the official configuration~\cite{ralu}.

\noindent\textbf{Bottleneck Sampling.}
We reimplement Bottleneck Sampling from the paper~\cite{bottleneck}. We scale the stage step counts
from the published $[6,20,8]$. We keep the stage sizes $[1,1/2,1]$, the schedule shifts $[9,6,9]$,
and the fractions $[1,0.8,0.6]$ of each stage's steps that run after re-noising.

\noindent\textbf{TeaCache.}
TeaCache~\cite{liu2025teacache} skips a step when a polynomial of the input change predicts a small
output change. We refit the polynomial on held-out development prompts, sweep the skip threshold, and
interpolate the threshold that matches the target speed.

\noindent\textbf{SPEED.}
SPEED~\cite{speed} uses DCT expansion with $S{=}2$ or $S{=}3$ stages. Its transition times come from the
population power law, fit to the latents of the same calibration set as Spectral Tracing. Two-stage SPEED expands $64^2\to128^2$ at $1024^2$ and $128^2\to256^2$ at $2048^2$; three-stage SPEED
expands $32^2\to64^2\to128^2$ and $64^2\to128^2\to256^2$.
The default setting is $\delta{=}0.01$. For the time-matched rows, we raise $\delta$, which delays every transition,
and take the point of a $\delta$ sweep whose mean time is closest to that of \abbrv. Two-stage SPEED does not reach
the time of \abbrv at $2048^2$, so we use its fastest setting, $\delta{=}0.16$.

\begin{table}[h]
  \centering
  \small
  \begin{tabular*}{\textwidth}{@{\extracolsep{\fill}}llcc@{}}  %
    \toprule
    Baseline & Matched knob & $1024^2$ & $2048^2$ \\
    \midrule
    RALU~\cite{ralu} & steps per stage & $[12,15,18]$ & $[5,6,7]$ \\
    Bottleneck~\cite{bottleneck} & steps per stage & $[12,39,15]$ & $[4,15,6]$ \\
    TeaCache~\cite{liu2025teacache} & skip threshold & 0.0784 & 0.3312 \\
    SPEED~\cite{speed} ($S{=}2$) & $\delta$ & 0.04 & 0.16$^\dagger$ \\
    SPEED~\cite{speed} ($S{=}3$) & $\delta$ & 0.04 & 0.05 \\
    \bottomrule
  \end{tabular*}
  \caption{\textbf{Time-matched baseline settings.} Each baseline keeps its published
  hyperparameters and scales one knob until its mean wall time matches that of \abbrv on FLUX.2 [klein]
  Base 9B~\cite{flux2klein}. Published settings: RALU's 5:6:7 ratio of stage steps, Bottleneck
  $[6,20,8]$, SPEED $\delta{=}0.01$. $^\dagger$The fastest setting of two-stage SPEED, still slower than \abbrv.}
  \label{tab:supp_baselines}
\end{table}

\subsection{Evaluation Protocol}
\label{sec:supp_eval}

\noindent\textbf{Image metrics.}
We score every generated image with seven per-image metrics, using the official code and weights, and report the mean
over the prompts of a set. Three measure prompt alignment and human preference: ImageReward~v1.0~\cite{imagereward}
and HPSv2.1~\cite{wu2023hpsv2}, which see the prompt, and the LAION aesthetic predictor~v2~\cite{schuhmann2022laion5b}
on CLIP ViT-L/14. These models resize the image to their $224^2$ input inside their own preprocessing, so they mostly
judge composition and global appearance. Four measure perceptual quality without a reference image: CLIP-IQA and
CLIP-IQA+~\cite{wang2023clipiqa}, TOPIQ (no-reference)~\cite{chen2024topiq}, and NIQE~\cite{mittal2013niqe}, all
computed with PyIQA~\cite{pyiqa}. We give them each image at its generated resolution, $1024^2$ or $2048^2$, without resizing, so
that they see the fine detail that a mistimed expansion affects. Every method of a comparison is scored on the same
prompts and seeds.

\noindent\textbf{Video metrics.}
We score every video with three standard suites, using the official code and weights, and report the mean over the 200
prompts. VideoAlign~\cite{liu2025videoalign} (VideoReward, a LoRA on Qwen2-VL-2B) rates visual quality (VQ), motion
quality (MQ), and text alignment (TA) from frames sampled at 2\,fps, and its overall score is their sum.
DOVER~\cite{wu2023dover} gives a technical and an aesthetic score and their fused overall score; its technical view
samples random fragments, so only means over many videos are comparable. VBench~\cite{huang2024vbench} gives the seven
dimensions that need no VBench prompt suite: subject consistency, background consistency, motion smoothness, temporal
flickering, dynamic degree (the fraction of videos it judges dynamic), aesthetic quality, and imaging quality (MUSIQ, on a
0--100 scale). \Cref{tab:video} reports VQ, MQ, DOVER overall, VBench imaging quality, and dynamic degree; the tables of
\cref{sec:supp_video} report every score. VBench scores the native videos, except at $1440{\times}2560$, where every
method is scored on the same $720{\times}1280$ copies, downscaled with a Lanczos filter and encoded losslessly.

\noindent\textbf{Timing.}
All methods of a prompt run back-to-back on the same NVIDIA B200 GPU, with no other process on it. Both images and videos are timed end-to-end, from text encoding, denoising process, to decoding,
including the online estimate and every expansion, synchronized on the GPU after one discarded warm-up. The speedup is the ratio of the mean times over
the same prompts.

\clearpage
\section{Additional Implementation Details}
\label{sec:supp_impl}

\begin{table}[h]  %
  \centering
  \small
  \begin{tabular*}{\textwidth}{@{\extracolsep{\fill}}lll@{}}  %
    \toprule
    Symbol & Meaning & Value or source \\
    \midrule
    \multicolumn{3}{@{}l}{\textit{Inputs}} \\
    $\delta$ & tolerance & 0.01, as SPEED~\cite{speed} \\
    $n_1$ & initial latent side & \cref{sec:supp_impl_video} \\
    $N$ & full-resolution side & \cref{tab:supp_models} \\
    $\Delta$ & step between tested sides & \cref{tab:supp_models} \\
    $t$ & times of the base solver & \cref{tab:supp_models} \\
    \midrule
    \multicolumn{3}{@{}l}{\textit{Calibrated once per model and resolution}} \\
    $m_\omega$, $\sigma_\omega$ & mean, s.d.\ of $\log P_\omega$ & full-res.\ latents \\
    $\varepsilon_\omega$ & VAE round-trip error & round trips \\
    $\mathcal W_n$ & observed rings, per side $n$ & $\varepsilon_\omega$, $\bar P_\omega$, $\delta$ \\
    $a_\omega$, $\lambda_\omega$, $R$ & VAE map, per side $n$ & Eq.~\eqref{eq:mapping} \\
    $\ell_{\omega_{\mathrm t}}$ & correlation length, per target ring & Eq.~\eqref{eq:prior} \\
    \midrule
    \multicolumn{3}{@{}l}{\textit{Closed form}} \\
    $\mathcal T_\delta$, $F$ & transition time, noise floor & $\delta$, Eq.~\eqref{eq:activation} \\
    \bottomrule
  \end{tabular*}
  \caption{\textbf{Parameters of \abbrv.} Every calibrated quantity comes from the latents of full-resolution
  generations of the model and their VAE round trips in the calibration set.}
  \label{tab:supp_params}
\end{table}

\subsection{Background: Spectral Noise Expansion}
\label{sec:supp_background}

We refer to SPEED~\cite{speed} for spectral autoregression and the derivation of the transition time
$\mathcal T_\delta$ (Eq.~\eqref{eq:activation}). We describe only how the latent is expanded at a
transition. At the transition time $t_i$, \textit{spectral noise expansion} expands the state $\mathbf{x}_{t_i}^{s_i}$ to
$\mathbf{x}_{t_i}^{s_{i+1}}$, with scale $s_i$ and $s_{i+1}$, respectively. It takes the DCT of the current state, keeps the low-frequency
coefficients, fills the new high-frequency coefficients with Gaussian noise scaled by $t_i$, and
inverts the transform at the larger size. The noise is the matching DCT coefficients of one
full-resolution draw, whose low band also starts the coarse trajectory. The added noise raises the
noise level, so spectral noise expansion rescales the state and aligns the timestep:
\begin{equation}
    \tilde{\mathbf{x}}_{\tilde{t}_i}^{s_{i+1}}
    =
    \frac{r}{1+(r-1)t_i} \mathbf{x}_{t_i}^{s_{i+1}},
    \qquad
    \tilde{t}_i
    =
    \frac{rt_i}{1+(r-1)t_i},
    \label{eq:align}
\end{equation}
where $r = s_{i+1}/s_i$. Denoising resumes from $\tilde t_i$ on the larger latent. \abbrv uses this
expansion unchanged, with the ratio $r=n'/n$ of Eq.~\eqref{eq:trace} chosen online for each sample. The alignment holds for
any ratio, and DCT padding embeds the coarse spectrum exactly at any ratio, so the same step serves every latent side.

\subsection{Power Estimation}
\label{sec:supp_impl_ml}

To estimate the spectral frontier and grow the latent resolution (Eq.~\eqref{eq:trace}), we need one number per tested latent resolution $m$: the full-resolution power $P_{\omega_{\mathrm t}}$ of
the current sample at the \emph{target ring} $\omega_{\mathrm t}=m/2\geq\omega_c$. The first test, $m=n$ and
$\omega_{\mathrm t}=\omega_c$, decides whether the latent grows, and the later tests decide its new side $n'$. \Cref{alg:estimate} computes it from the denoiser call that the solver makes anyway, in the two
steps of \cref{sec:ml}: reliable power observations on low-frequency rings, and the power inference at the target ring. Every statistic it uses is measured once per
model and resolution on a calibration set of samples, indexed by $j$. With $\mathcal E$ and
$\mathcal D$ the VAE encoder and decoder, we decode the final latent $\mathbf z_j$ of generation $j$ and re-encode it,
$\mathbf u_j=\mathcal E(\mathcal D(\mathbf z_j))$, with ring powers $P_{\omega,j}=\langle\mathbf u_j,\mathbf u_j\rangle_\omega$. No network is
trained, and no denoising trajectory is used.

\begin{algorithm}[t]  %
\caption{Power estimate $\log P_{\omega_{\mathrm t}}\approx\mathcal N(\mu,\eta^2)$ at a target ring $\omega_{\mathrm t}$ from one step on a latent of side $n$}
\label{alg:estimate}
\begin{algorithmic}[1]
\Require $\mathbf x_t$, $\hat{\mathbf x}_0$, time $t$, latent side $n$, target ring $\omega_{\mathrm t}\geq n/2$; calibration for side $n$: $\mathcal W_n$, $m_\omega$, $\sigma_\omega$, $\ell_{\omega_{\mathrm t}}$, $a_\omega$, $\lambda_\omega$, $R$
\State $\mathcal W \gets \{\omega\in\mathcal W_n : C_\omega(t)>0\}$ \Comment{Eq.~\eqref{eq:crosspower}}
\For{$\omega\in\mathcal W$}
  \State $y_\omega \gets \log C_\omega(t) - m_\omega - a_\omega$ \Comment{Eq.~\eqref{eq:observations}}
  \State $\nu_\omega \gets \big(\langle\hat{\mathbf x}_0,\hat{\mathbf x}_0\rangle_\omega\,/\,(N_\omega\,q(t)\,\bar C_\omega^2)\big)^{1/2}$, \ $\bar C_\omega=e^{m_\omega+a_\omega}$ \Comment{Eq.~\eqref{eq:noise}}
\EndFor
\State $K_{\omega\omega'} \gets \sigma_\omega \sigma_{\omega'}\exp(-|\log\omega-\log\omega'|/\ell_{\omega_{\mathrm t}})$ for $\omega,\omega'\in\mathcal W\cup\{\omega_{\mathrm t}\}$ \Comment{Eq.~\eqref{eq:prior}}
\State $b_\omega \gets \lambda_\omega K_{\omega\omega_{\mathrm t}}/K_{\omega_{\mathrm t}\omega_{\mathrm t}}$ \Comment{Eq.~\eqref{eq:coefficients}}
\State $\Sigma \gets \Lambda\big(K_{\mathcal W\mathcal W}-K_{\mathcal W\omega_{\mathrm t}}K_{\omega_{\mathrm t}\mathcal W}/K_{\omega_{\mathrm t}\omega_{\mathrm t}}\big)\Lambda + R_{\mathcal W\mathcal W} + \mathrm{diag}(\nu^2)$, \ $\Lambda=\mathrm{diag}(\lambda)$ \Comment{Eq.~\eqref{eq:covariance}}
\State $I \gets b^\top \Sigma^{-1}b$
\State \Return $\mu = m_{\omega_{\mathrm t}} + b^\top \Sigma^{-1}y\,/\,I,\quad \eta = I^{-1/2}$ \Comment{Eq.~\eqref{eq:power-estimate}}
\end{algorithmic}
\end{algorithm}

\noindent\textbf{Notation.}
We make the ring product of \cref{sec:prelim} precise. The \textit{ring} $\mathcal{R}_\omega$ is the set of 2D frequencies $\boldsymbol\xi$ whose radius in cycles per image
rounds to $\omega$. For latents $\mathbf f$ and $\mathbf g$ with $n_{\rm ch}$ channels,
\begin{equation}
  \langle\mathbf f,\mathbf g\rangle_\omega
  =\frac{\sum_{\boldsymbol\xi\in\mathcal{R}_\omega}\sum_{k=1}^{n_{\rm ch}}
  f^{(\boldsymbol\xi,k)}\overline{g^{(\boldsymbol\xi,k)}}}
  {n_{\rm ch}|\mathcal{R}_\omega|},
  \label{eq:ring}
\end{equation}
where $f^{(\boldsymbol\xi,k)}$ is the orthonormal 2D FFT coefficient of channel $k$, so noise has unit power. We write
$q(t)=(1-t)^2/t^2$. Under Eq.~\eqref{eq:fm}, a coefficient of clean power $P$ has SNR $qP$ at time $t$.

\noindent\textbf{Noise floor.}
Natural images have power spectra that fall with frequency~\cite{field1987,vanderschaaf1996}, while the noise is white.
High frequencies therefore have the lowest SNR, and diffusion models form an image coarse to
fine~\cite{rissanen2023,dieleman2024,falck2025fourier}. SPEED~\cite{speed} (Prop.~1) shows that filling a ring of power $P$ with noise costs a velocity error of at most $\delta$ while its SNR is at
most $S_\delta(P)=\delta/(1+P-\delta)$.
Solving $qP=S_\delta(P)$ for $t$ gives $\mathcal T_\delta$ of Eq.~\eqref{eq:activation}, and solving it for $P$ gives its inverse,
the noise floor, in closed form,
\begin{equation}
  F(t)=\tfrac12\Big(\sqrt{(1-\delta)^2+4\delta/q(t)}-(1-\delta)\Big),
\end{equation}
which falls from $\infty$ at $t=1$ to $0$ at $t=0$. The power law holds only on average: the spectral slope varies from
image to image~\cite{vanderschaaf1996,torralba2003}. A smooth sample crosses the floor later than the mean, and a detailed
one earlier. This per-sample difference is what the estimator measures.

\begin{wrapfigure}{r}{0.46\textwidth}  %
  \centering\vspace{-1.2em}
  \includegraphics[width=\linewidth]{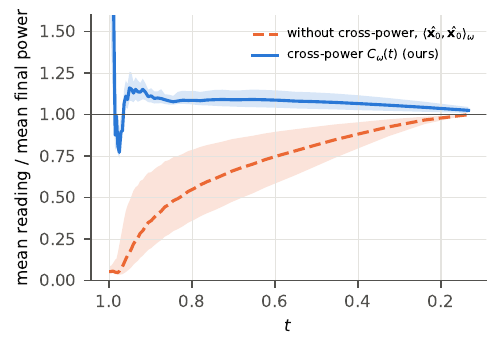}
  \caption{\textbf{Cross-power on real trajectories}: 1{,}000 trajectories on the $64^2$ latent, the random prompts of \cref{tab:main}. For each ring $\omega=2,\dots,32$, the mean reading over samples divided by the mean power of the final $64^2$ latent. Lines are the median over rings, shading their 25--75\% range. The cross-power $C_\omega(t)$ (Eq.~\eqref{eq:crosspower}, solid) is close to the final power in early denoising time. Without cross-power, the power of the posterior mean $\langle\hat{\mathbf x}_0,\hat{\mathbf x}_0\rangle_\omega$ (dashed) falls short by the posterior variance.}
  \label{fig:supp_crosspower}
\end{wrapfigure}

\paragraph{Step 1: reliable power observations.}
A denoiser trained with the squared loss approximates the posterior mean, $\hat{\mathbf x}_0\approx\mathbb E[\mathbf x_0\mid\mathbf x_t]$~\cite{efron2011tweedie,lipman2023flow}. For the exact posterior mean, the power of its output underestimates the clean power $P^{(n)}_\omega$ of the latent with resolution $n$ in expectation by the expected posterior variance: $\mathbb E\langle\hat{\mathbf x}_0,\hat{\mathbf x}_0\rangle_\omega=\mathbb E P^{(n)}_\omega-\mathbb E\langle\mathbf x_0-\hat{\mathbf x}_0,\mathbf x_0-\hat{\mathbf x}_0\rangle_\omega$. The cross-power $C_\omega(t)$ (Eq.~\eqref{eq:crosspower}) avoids this bias. By the tower property, $\mathbb E\langle\mathbf x_t,\hat{\mathbf x}_0\rangle_\omega=\mathbb E\langle\mathbf x_t,\mathbf x_0\rangle_\omega=(1-t)\mathbb E P^{(n)}_\omega,$ assuming the independence of $\boldsymbol\epsilon$ and $\mathbf x_0$ and the zero mean of $\boldsymbol\epsilon$. Hence $\mathbb E C_\omega(t)=\mathbb E P^{(n)}_\omega$. This holds in expectation over samples for an exact posterior-mean denoiser on the forward process. We check it on real trajectories (\cref{fig:supp_crosspower}): there, pooled over all rings of the latent, the mean of $C_\omega(t)$ is
within about $10\%$ of the final power after the first steps, while
$\langle\hat{\mathbf x}_0,\hat{\mathbf x}_0\rangle_\omega$ stays low.

\begin{figure}[h]  %
  \centering
  \begin{minipage}[c]{0.48\textwidth}
    \includegraphics[width=\linewidth]{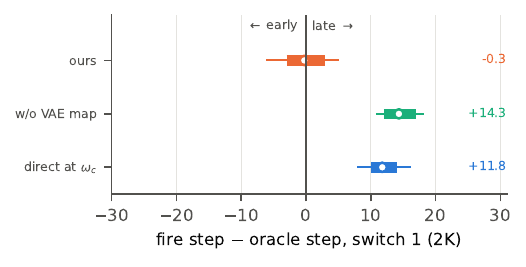}
  \end{minipage}\hfill
  \begin{minipage}[c]{0.49\textwidth}
    \caption{\textbf{Each estimate of the coarse-Nyquist power $P_{\omega_c}$ used as the transition test}, at the first expansion (from the $64^2$ latent) on the 1{,}000 random prompts of \cref{tab:main} ($2048^2$): first estimated transition step minus the per-sample oracle step, the transition rule at the sample's true power (bars 25--75\%, lines 10--90\%, circles and numbers: means). Each row is a full run of the sampler with that estimate in the test. Without the VAE map (green), or by directly reading the coarse-Nyquist frequency without inferring from reliable frequencies (blue), estimates are inaccurate.}
    \label{fig:supp_ablation_fire}
  \end{minipage}
\end{figure}

\noindent\textit{Which rings to read.}
The frontier keeps the rings whose power is above the noise floor. A reading needs more: its ring must also be above the
precision of the VAE that defines the latent. Let $\varepsilon_\omega$ be the relative round-trip error of ring $\omega$, which is the power of
$\mathcal E(\mathcal D(\mathbf u_j))-\mathbf u_j$ on the ring, summed over $j$ and divided by $\sum_j P_{\omega,j}$. Below it, the ring's content is not yet formed, and the error of its reading is not the sampling
noise of the cross-power. With $\bar P_\omega$ the mean of $P_{\omega,j}$, we read the rings that pass this test at
$t_c=\mathcal T_\delta(\bar P_{\omega_c})$, the time the boundary ring emerges on average:
\begin{equation}
  \mathcal W_n=\{2,\dots,\omega_{\mathcal W}\},\qquad
  \omega_{\mathcal W}=\max\{\omega:\ q(t_c)\,\bar P_\omega\geq\varepsilon_\omega\},
\end{equation}
the same form as the frontier (Eq.~\eqref{eq:frontier}), with the SNR in place of the power and the VAE's precision in
place of the noise floor. The set is therefore fixed per latent side
in advance, on the rings where the VAE map is calibrated. At each step, rings with $C_\omega(t)\leq0$ are dropped.
Estimating the power of target frequencies from $\mathcal{W}_n$ yields more accurate estimates than directly reading the Nyquist frequency $\omega_c$, as shown in \cref{fig:supp_ablation_fire}.

\begin{wrapfigure}{r}{0.46\textwidth}  %
  \centering\vspace{-1.2em}
  \includegraphics[width=\linewidth]{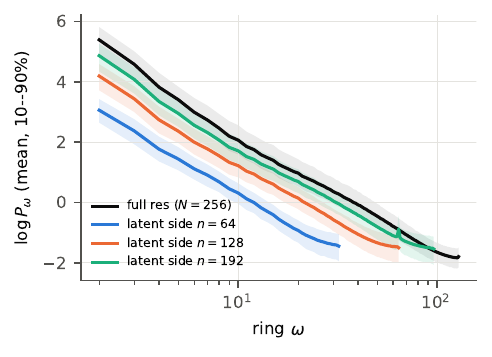}
  \caption{\textbf{VAE map between resolutions} (Eq.~\eqref{eq:mapping}), each full-resolution image is downsampled and encoded at side $n$. Mean log ring power (10--90\% shaded) of the full-resolution latent and of the side-$n$ latents of the same images, at $2048^2$. A coarse latent is not the low-frequency part of the full-resolution one: its power is lower by a shift $a_\omega$ that shrinks as $n$ grows ($-2.3$ to $-1.7$ at $n=64$, $-1.2$ to $-0.6$ at $n=128$, $-0.5$ to $+0.1$ at $n=192$) and bends upward near its own Nyquist ring.}
  \label{fig:supp_vae_map}
\end{wrapfigure}

\noindent\textit{From the coarse latent to full resolution.}
We write the full-resolution log power as $\log P_\omega=m_\omega+d_\omega$, where $m_\omega$ and $\sigma_\omega^2$ are the
mean and variance of $\log P_{\omega,j}$, and $d_\omega$ is this sample's deviation. The readings are
powers of the coarse latent, and VAEs are not equivariant to scaling~\cite{kouzelis2025eqvae}: a downsampled image is not
encoded as the low frequencies of the full-resolution latent. We therefore calibrate, per latent side $n$, an affine map in log
power,
\begin{equation}
  \log P_\omega^{(n)}=m_\omega+a_\omega+\lambda_\omega d_\omega+e_\omega,
  \label{eq:mapping}
\end{equation}
where $a_\omega$ is the mean shift between the two sides, $\lambda_\omega$ scales
the deviation, and $e_\omega$ is the map error with covariance $R_{\omega\omega'}$. We fit $a_\omega$ and $\lambda_\omega$
on each $\omega\in\mathcal W_n$ as the intercept and slope of the regression of
$\log\langle\mathbf u^{(n)}_j,\mathbf u^{(n)}_j\rangle_\omega-m_\omega$ on $d_{\omega,j}=\log P_{\omega,j}-m_\omega$, where
$\mathbf u^{(n)}_j=\mathcal E(A_n\mathcal D(\mathbf z_j))$ encodes the image area-downsampled to the pixel size of side
$n$; $R$ is the covariance of the residuals. Subtracting the expected coarse log
power gives the observations
\begin{equation}
  [\mathbf y(t)]_\omega=\log C_{\omega}(t)-m_\omega-a_\omega,
  \quad \omega\in\mathcal W,
  \label{eq:observations}
\end{equation}
each of which measures $\lambda_\omega d_\omega$ up to map error and reading noise $\nu_\omega(t)$.
The map $\mathcal M_s$ of
the main text (Eq.~\eqref{eq:VAEmapping}), with $s=n/N$, is the inversion $\widehat{\log P}_\omega=m_\omega+[\mathbf y(t)]_\omega/\lambda_\omega$.
\Cref{fig:supp_vae_map} shows the two spectra.
The reading noise comes from the part $\tfrac{t}{1-t}\operatorname{Re}\langle
\boldsymbol\epsilon,\hat{\mathbf x}_0\rangle_\omega$, an average over the $N_\omega=n_{\rm ch}|\mathcal R_\omega|$
coefficients of the ring. To first order, the standard deviation of $\log C_\omega$, and hence of $[\mathbf y(t)]_\omega$, is
\begin{equation}
  \nu_\omega(t)=\frac{1}{\sqrt{N_\omega\,q(t)\,\bar C_\omega}}\,
  \sqrt{\frac{\langle\hat{\mathbf x}_0,\hat{\mathbf x}_0\rangle_\omega}{\bar C_\omega}}\;\approx\;
  \frac{1}{\sqrt{N_\omega\,\mathrm{SNR}_\omega(t)}},
  \label{eq:noise}
\end{equation}
with $\bar C_\omega=e^{m_\omega+a_\omega}$ the expected coarse power and
$\mathrm{SNR}_\omega(t)=q(t)\bar C_\omega$. The approximation holds once $\hat{\mathbf x}_0$ carries the ring's power. A
reading is reliable when its ring has many coefficients and a high SNR, so early readings count less, the uncertainty
of the target power estimate is wide, and the test waits. Dropping the VAE map, as in the ablations of
\cref{tab:ablation_predictor} and in \cref{fig:supp_ablation_fire}, makes nearly every sample fire late.

\begin{figure}[!b]  %
  \centering
  \begin{minipage}[c]{0.36\textwidth}
    \includegraphics[width=\linewidth]{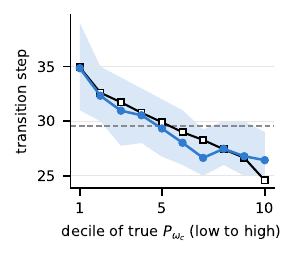}
  \end{minipage}\hfill
  \begin{minipage}[c]{0.6\textwidth}
    \caption{\textbf{The online power estimate follows the oracle schedule across the power range.} The step of
  the first expansion from the $64^2$ latent at $2048^2$, as the mean per decile of the true power $P_{\omega_c}$ at  frequency $\omega_c{=}32$, measured on the noise-matched full-resolution generation. Oracle (black squares):
  the transition rule at that measured power. Ours (blue circles; shading: interquartile range of our step): the online
  estimate of Sec.~\ref{sec:ml}, computed from the coarse trajectory alone. Average (grey dashed): the oracle step
  averaged over all prompts, the one step a fixed schedule would give every sample.
  FLUX.2~[klein] on the 1{,}000 random Aesthetic-Train-V2 prompts of \cref{tab:main}, $\delta{=}0.01$.}
    \label{fig:k_deciles}
  \end{minipage}
\end{figure}

\paragraph{Step 2: power inference at the target frequencies.}
The target ring $\omega_\mathrm{t}$ lies above the observed rings $\mathcal{W}_n$, so we predict it from them. Natural-image statistics are close to scale
invariant~\cite{ruderman1994,field1987}, and the slope varies per image~\cite{torralba2003}, so deviations at nearby
frequencies move together, and the closeness of two frequencies is their ratio. We model the deviations as jointly
zero-mean Gaussian, with a correlation that decays with separation in log frequency,
\begin{equation}
  K_{\omega \omega'}=\sigma_\omega \sigma_{\omega'}
  \exp\!\left(-\frac{|\log \omega-\log \omega'|}{\ell_{\omega_{\mathrm t}}}\right),
  \label{eq:prior}
\end{equation}
the stationary Gaussian Markov model in log frequency~\cite[Ch.~4.2]{rasmussen2006gp}. The correlation length
$\ell_{\omega_{\mathrm t}}$ of each target ring is the least-squares fit of Eq.~\eqref{eq:prior} to the measured correlations
of $d_{\omega,j}$ and $d_{\omega',j}$. Conditioning on $d_{\omega_{\mathrm t}}$ gives
$\mathbf y(t)\mid d_{\omega_{\mathrm t}}\sim\mathcal N(\mathbf b\,d_{\omega_{\mathrm t}},\Sigma(t))$ with
\begin{equation}
  [\mathbf b]_\omega=\lambda_\omega\frac{K_{\omega \omega_{\mathrm t}}}{K_{\omega_{\mathrm t}\omega_{\mathrm t}}},
  \label{eq:coefficients}
\end{equation}
\begin{equation}
  \begin{aligned}
  \relax[\Sigma(t)]_{\omega \omega'}
     &=\lambda_\omega \lambda_{\omega'}\!\left(K_{\omega \omega'}-
       \frac{K_{\omega \omega_{\mathrm t}}K_{\omega_{\mathrm t} \omega'}}{K_{\omega_{\mathrm t}\omega_{\mathrm t}}}\right)\\
     &\quad+R_{\omega \omega'}+\mathbf{1}_{\omega=\omega'}\nu_{\omega}(t)^{2}.
  \end{aligned}
  \label{eq:covariance}
\end{equation}
The three terms of $\Sigma$ are the variation that $d_{\omega_{\mathrm t}}$ does not explain, the map error, and the reading
noise. Maximizing the likelihood in $d_{\omega_{\mathrm t}}$ (the operator $\operatorname{MLE}_{\omega_{\mathrm t}}$ of
Eq.~\eqref{eq:MLEoperator}) gives the generalized least-squares estimate and its standard error,
\begin{equation}
  \begin{aligned}
    \widehat d_{\omega_{\mathrm t}}(t)
       &=\frac{\mathbf b^{\top}\Sigma(t)^{-1}\mathbf y(t)}
               {\mathbf b^{\top}\Sigma(t)^{-1}\mathbf b},\quad
    \eta(t)=\left(\mathbf b^{\top}\Sigma(t)^{-1}\mathbf b\right)^{-1/2},\\
    \log P_{\omega_{\mathrm t}}&\approx\mathcal{N}\big(\mu,\eta(t)^2\big),\quad \mu=m_{\omega_{\mathrm t}}+\widehat{d}_{\omega_{\mathrm t}}(t).
  \end{aligned}
  \label{eq:power-estimate}
\end{equation}

\paragraph{Point estimate.}
The test is repeated at every step, and a latent cannot shrink, so a single overestimate would trigger a permanent
expansion. We therefore use the mode $\widehat P_{\omega_{\mathrm t}}(t)=\exp(\mu-\eta(t)^2)$ of the lognormal
(Eq.~\eqref{eq:MLEoperator}), which discounts the estimate by its own uncertainty.

\noindent\textbf{Transition rule and cost.}
\label{sec:supp_impl_switch}
After the step from $t$ to $t'$, the latent grows at $t'$ if $\widehat P_{\omega_c}(t)\geq F(t')$
(Eq.~\eqref{eq:trace}). The online work is FFTs, ring averages, and a linear solve of size $|\mathcal W|$. No extra denoiser evaluation is needed.

\noindent\textbf{Accuracy of the estimate.}
\Cref{fig:k_deciles} compares the schedule that the estimate produces with an oracle: the same transition rule
is evaluated at the final full-resolution spectral power of the sample. The
oracle step of the first expansion from $64^2$ latent falls steadily with power, from step 35 for the lowest power decile
to step 25 for the highest power decile at $2048^2$, while a single average step would expand every sample at step 30. Spectral Tracing
follows the oracle across the whole range.

\subsection{Growing to the Estimated Frontier}
\label{sec:supp_impl_tracking}

\noindent\textbf{Latent sides tested.}
\label{sec:candidates}
Eq.~\eqref{eq:trace} tests the sides $m=n,n+\Delta,\dots,N$, with $\Delta$ the smallest side change that the backbone's
tokenizer accepts and that adds at least one ring (\cref{tab:supp_models}). Each side has its own VAE map, calibrated in
advance, and each is tested at its Nyquist ring with \cref{alg:estimate}, target $\omega_{\mathrm t}=m/2$, using the same
readings of the current latent. We assume diffusion samples coarse-to-fine in frequency for each sample, so the first side whose estimated power is below the floor is just above the frontier of the estimate. We therefore grow the latent to the corresponding resolution.

\clearpage
\section{Extended Image Generation Results}
\label{sec:supp_image}

\subsection{Extended Quantitative Comparisons}
\label{sec:supp_image_quant}

\noindent\textbf{Baseline comparisons.}
\Cref{tab:supp_main} repeats \cref{tab:main} at $1024^2$ and $2048^2$, on all prompts and on the prompts with the
highest and the lowest power (top and bottom 5\%). At $2048^2$, \abbrv is $4.73\times$ faster than full resolution
with comparable image quality. At the same speed, TeaCache, Bottleneck Sampling, and RALU lose image quality, while
time-matched SPEED is comparable to \abbrv. At its default setting, SPEED is slower than \abbrv. At $1024^2$, the
full-resolution latent is only $128^2$, so the speedup of \abbrv is smaller, $1.56$ to $2.00\times$. At both
resolutions, \abbrv is fastest on the low-power prompts and slowest on the high-power prompts, because it sets the
schedule from the content of each prompt.

\begin{table*}[!ht]
  \centering
  \setlength{\tabcolsep}{2pt}
  \resizebox{\textwidth}{!}{%
  \begin{tabular}{cl cccccccc cccccccc cccccccc}
    \toprule
    && \multicolumn{8}{c}{All prompts}
    & \multicolumn{8}{c}{\cellcolor{highpow}Top 5\% power}
    & \multicolumn{8}{c}{\cellcolor{lowpow}Bottom 5\% power} \\
    \cmidrule(lr){3-10} \cmidrule(lr){11-18} \cmidrule(lr){19-26}
    & Method
    & IR$\uparrow$ & H2.1$\uparrow$ & Aes.$\uparrow$ & CQA$\uparrow$ & CQA+$\uparrow$ & TOPIQ$\uparrow$ & NIQE$\downarrow$ & Spd.$\uparrow$
    & IR$\uparrow$ & H2.1$\uparrow$ & Aes.$\uparrow$ & CQA$\uparrow$ & CQA+$\uparrow$ & TOPIQ$\uparrow$ & NIQE$\downarrow$ & Spd.$\uparrow$
    & IR$\uparrow$ & H2.1$\uparrow$ & Aes.$\uparrow$ & CQA$\uparrow$ & CQA+$\uparrow$ & TOPIQ$\uparrow$ & NIQE$\downarrow$ & Spd.$\uparrow$ \\
    \midrule
    \multirow{9}{*}{\rotatebox[origin=c]{90}{$1024^2$}} & Full res
    & 0.91 & 27.28 & 5.44 & 0.65 & 0.68 & 0.61 & 4.18 & 1.00$\times$
    & 0.80 & 27.35 & 5.41 & 0.70 & 0.73 & 0.68 & 3.14 & 1.00$\times$
    & 0.91 & 27.27 & 5.31 & 0.63 & 0.61 & 0.53 & 6.86 & 1.00$\times$ \\
    \cmidrule(l){2-26}
     & SPEED~\cite{speed} ($S{=}2$), default
    & 0.95 & 27.39 & 5.45 & \secondcell{0.67} & \secondcell{0.70} & \secondcell{0.64} & 3.92 & 1.37$\times$
    & 0.81 & 27.21 & 5.44 & 0.73 & 0.75 & 0.71 & \secondcell{3.15} & 1.38$\times$
    & \secondcell{0.96} & 27.51 & \secondcell{5.31} & \secondcell{0.63} & \secondcell{0.63} & 0.56 & 6.70 & 1.38$\times$ \\
     & SPEED~\cite{speed} ($S{=}3$), default
    & 0.95 & 27.50 & \secondcell{5.46} & \secondcell{0.67} & 0.71 & 0.65 & 3.87 & 1.42$\times$
    & 0.78 & 27.11 & 5.45 & 0.73 & 0.75 & 0.71 & 3.18 & 1.42$\times$
    & \secondcell{0.96} & 27.53 & 5.29 & \secondcell{0.63} & 0.64 & \secondcell{0.57} & 6.58 & 1.43$\times$ \\
    \cmidrule(l){2-26}
     & SPEED~\cite{speed} ($S{=}2$), time-matched
    & 0.95 & 27.41 & 5.45 & \secondcell{0.67} & \secondcell{0.70} & \secondcell{0.64} & 3.89 & 1.64$\times$
    & \secondcell{0.82} & \secondcell{27.40} & 5.46 & 0.73 & 0.75 & 0.71 & \bestcell{3.11} & 1.65$\times$
    & \secondcell{0.96} & \secondcell{27.54} & \secondcell{5.31} & \secondcell{0.63} & \secondcell{0.63} & 0.56 & 6.61 & 1.65$\times$ \\
     & SPEED~\cite{speed} ($S{=}3$), time-matched
    & \bestcell{0.98} & \secondcell{27.55} & 5.47 & 0.68 & 0.71 & 0.65 & \secondcell{3.79} & 1.75$\times$
    & 0.80 & 27.26 & 5.46 & 0.73 & 0.75 & 0.71 & 3.18 & 1.74$\times$
    & \bestcell{0.98} & \bestcell{27.65} & \bestcell{5.32} & \bestcell{0.64} & 0.64 & 0.58 & \secondcell{6.27} & 1.77$\times$ \\
     & TeaCache~\cite{liu2025teacache}, time-matched
    & 0.90 & 27.13 & 5.43 & 0.64 & 0.67 & 0.60 & 4.23 & 1.60$\times$
    & 0.77 & 27.20 & 5.40 & 0.70 & 0.72 & 0.68 & 3.18 & 1.62$\times$
    & 0.89 & 27.09 & 5.30 & 0.62 & 0.61 & 0.52 & 6.90 & 1.61$\times$ \\
     & Bottleneck~\cite{bottleneck}, time-matched
    & 0.81 & 26.77 & 5.47 & 0.66 & 0.67 & 0.60 & 4.54 & 1.60$\times$
    & 0.73 & 27.02 & \secondcell{5.47} & \secondcell{0.72} & 0.71 & 0.66 & 3.55 & 1.61$\times$
    & 0.85 & 27.01 & \bestcell{5.32} & \bestcell{0.64} & 0.62 & 0.55 & 7.08 & 1.60$\times$ \\
     & RALU~\cite{ralu}, time-matched
    & 0.86 & 26.72 & 5.42 & 0.66 & 0.69 & 0.63 & 3.89 & 1.61$\times$
    & 0.67 & 26.42 & 5.42 & \secondcell{0.72} & \secondcell{0.73} & \secondcell{0.69} & 3.31 & 1.60$\times$
    & 0.88 & 26.80 & 5.27 & 0.62 & 0.61 & 0.54 & 6.36 & 1.62$\times$ \\
    \cmidrule(l){2-26}
     & \textbf{\abbrv}
    & \secondcell{0.97} & \bestcell{27.60} & \bestcell{5.47} & \bestcell{0.68} & \bestcell{0.71} & \bestcell{0.65} & \bestcell{3.78} & 1.70$\times$
    & \bestcell{0.83} & \bestcell{27.58} & \bestcell{5.48} & \bestcell{0.73} & \bestcell{0.75} & \bestcell{0.71} & 3.21 & 1.56$\times$
    & 0.94 & 27.37 & 5.30 & \secondcell{0.63} & \bestcell{0.64} & \bestcell{0.58} & \bestcell{5.98} & 2.00$\times$ \\
    \midrule
    \multirow{9}{*}{\rotatebox[origin=c]{90}{$2048^2$}} & Full res
    & 0.88 & 27.19 & 5.44 & 0.60 & 0.63 & 0.49 & 4.61 & 1.00$\times$
    & 0.77 & 27.55 & 5.44 & 0.63 & 0.68 & 0.53 & 3.78 & 1.00$\times$
    & 0.85 & 26.64 & 5.30 & 0.62 & 0.56 & 0.44 & 7.07 & 1.00$\times$ \\
    \cmidrule(l){2-26}
     & SPEED~\cite{speed} ($S{=}2$), default
    & \secondcell{0.90} & \secondcell{27.46} & 5.47 & 0.64 & \secondcell{0.65} & 0.54 & 4.54 & 2.45$\times$
    & \secondcell{0.77} & \secondcell{27.60} & 5.47 & 0.68 & 0.70 & 0.60 & 3.41 & 2.44$\times$
    & 0.93 & 27.21 & \bestcell{5.33} & 0.65 & \secondcell{0.59} & 0.48 & 6.98 & 2.45$\times$ \\
     & SPEED~\cite{speed} ($S{=}3$), default
    & 0.89 & 27.40 & 5.49 & \secondcell{0.65} & 0.67 & \secondcell{0.56} & 4.13 & 2.88$\times$
    & 0.70 & 27.22 & 5.48 & \secondcell{0.70} & \secondcell{0.72} & \secondcell{0.63} & 3.27 & 2.86$\times$
    & \bestcell{0.96} & \secondcell{27.34} & \bestcell{5.33} & 0.65 & 0.60 & \secondcell{0.50} & 6.87 & 2.87$\times$ \\
    \cmidrule(l){2-26}
     & SPEED~\cite{speed} ($S{=}2$), time-matched
    & 0.88 & 27.29 & 5.44 & 0.64 & \secondcell{0.65} & 0.55 & 4.21 & 4.10$\times$
    & \bestcell{0.78} & 27.59 & 5.44 & 0.68 & 0.69 & 0.61 & 3.22 & 4.08$\times$
    & 0.91 & 26.97 & 5.29 & 0.65 & 0.58 & 0.49 & 6.79 & 4.09$\times$ \\
     & SPEED~\cite{speed} ($S{=}3$), time-matched
    & \secondcell{0.90} & 27.37 & \secondcell{5.48} & 0.66 & 0.67 & 0.58 & \bestcell{3.97} & 4.79$\times$
    & 0.75 & 27.37 & \secondcell{5.50} & \secondcell{0.70} & \secondcell{0.72} & 0.64 & \bestcell{3.10} & 4.71$\times$
    & \secondcell{0.95} & \bestcell{27.35} & \secondcell{5.32} & 0.65 & 0.60 & 0.52 & \secondcell{6.61} & 4.75$\times$ \\
     & TeaCache~\cite{liu2025teacache}, time-matched
    & 0.79 & 26.11 & 5.38 & 0.58 & 0.60 & 0.47 & 4.77 & 4.77$\times$
    & 0.65 & 26.41 & 5.37 & 0.60 & 0.64 & 0.51 & 3.80 & 4.76$\times$
    & 0.74 & 25.63 & 5.25 & 0.61 & 0.54 & 0.41 & 7.43 & 4.77$\times$ \\
     & Bottleneck~\cite{bottleneck}, time-matched
    & 0.61 & 25.14 & 5.42 & 0.56 & 0.55 & 0.44 & 6.35 & 4.85$\times$
    & 0.44 & 24.99 & 5.41 & 0.56 & 0.57 & 0.47 & 5.20 & 4.85$\times$
    & 0.67 & 25.11 & 5.25 & 0.61 & 0.53 & 0.42 & 8.81 & 4.86$\times$ \\
     & RALU~\cite{ralu}, time-matched
    & 0.58 & 25.19 & 5.40 & 0.58 & 0.60 & 0.50 & 4.77 & 4.74$\times$
    & 0.31 & 24.73 & 5.41 & 0.64 & 0.67 & 0.59 & 3.72 & 4.64$\times$
    & 0.65 & 25.29 & 5.24 & \secondcell{0.62} & 0.54 & 0.44 & 7.55 & 4.68$\times$ \\
    \cmidrule(l){2-26}
     & \textbf{\abbrv}
    & \bestcell{0.91} & \bestcell{27.49} & \bestcell{5.49} & \bestcell{0.66} & \bestcell{0.67} & \bestcell{0.58} & \secondcell{3.98} & 4.73$\times$
    & \secondcell{0.77} & \bestcell{27.75} & \bestcell{5.51} & \bestcell{0.71} & \bestcell{0.73} & \bestcell{0.64} & \secondcell{3.12} & 3.94$\times$
    & 0.91 & 27.00 & \secondcell{5.32} & \bestcell{0.65} & \bestcell{0.60} & \bestcell{0.52} & \bestcell{6.32} & 5.45$\times$ \\
    \bottomrule
  \end{tabular}}
  \caption{\textbf{\abbrv is faster than full resolution at both resolutions, with comparable quality.} \Cref{tab:main} at $1024^2$ and $2048^2$. We compare with training-free acceleration
  baselines on the Aesthetic-Train-V2 test captions~\cite{zhang2025diffusion4k,zhang2025uhr}. Columns show all
  prompts and the highest- (\powtag{highpow}{top}) and lowest-power (\powtag{lowpow}{bottom}) 5\% of prompts.
  Time-matched rows are set as in \cref{tab:main}. Abbreviations as in \cref{tab:main}.}
  \label{tab:supp_main}
\end{table*}

\clearpage
\subsection{Extended Qualitative Comparisons}
\label{sec:supp_image_qual}

\begin{figure*}[p]
  \centering
  \includegraphics[width=0.99\textwidth]{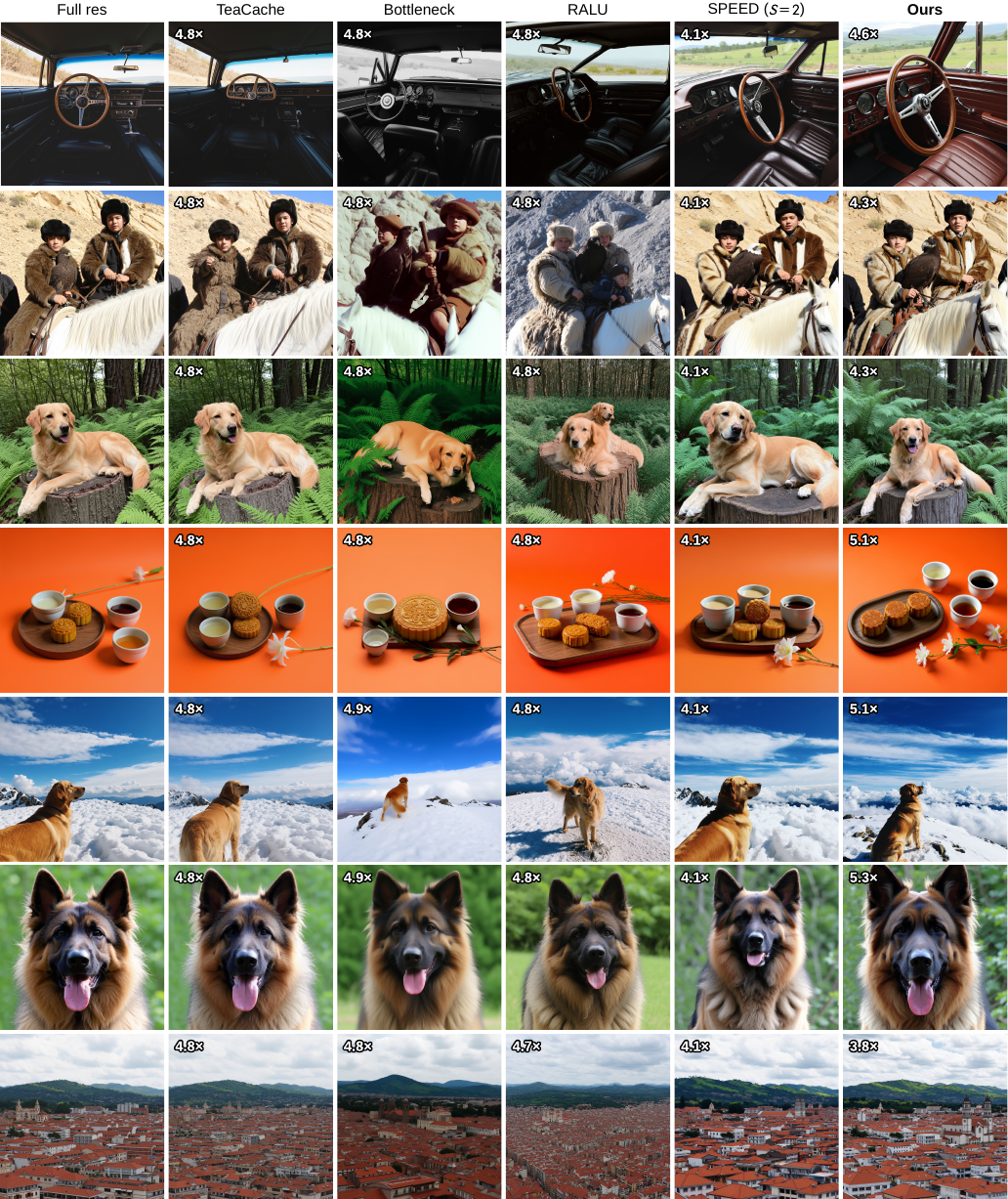}
  \caption{\textbf{Qualitative comparison on Aesthetic-Train-V2 test prompts.} Full-resolution sampling,
  TeaCache~\cite{liu2025teacache}, Bottleneck Sampling~\cite{bottleneck}, RALU~\cite{ralu}, two-stage SPEED~\cite{speed},
  all time-matched as in \cref{tab:main}, and \abbrv at $2048^2$, with the same prompt and initial noise in each row. Numbers are each image's speedup over full
  resolution.}
  \label{fig:supp_qual_high}
\end{figure*}

\begin{figure*}[p]
  \centering
  \includegraphics[width=0.99\textwidth]{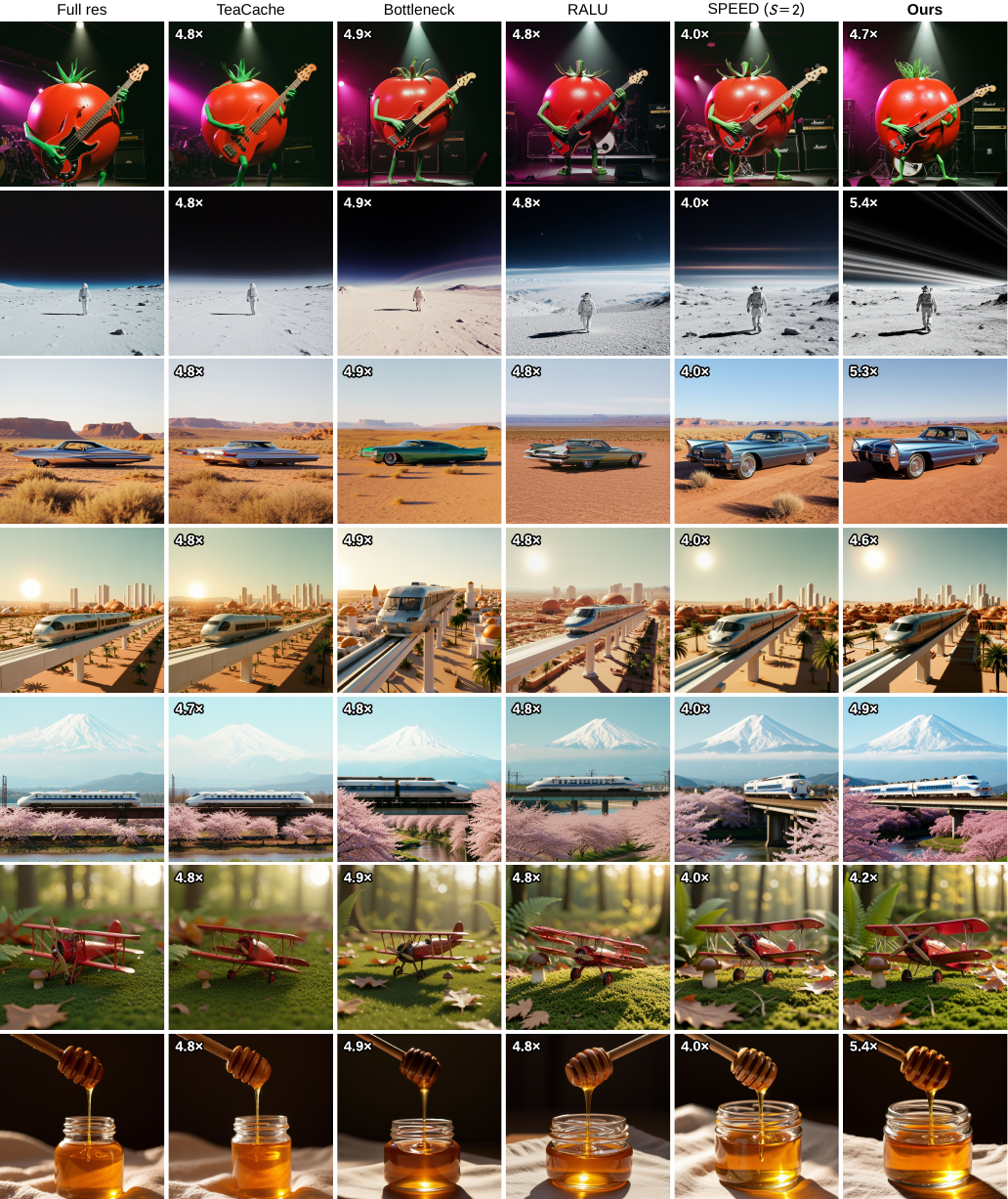}
  \caption{\textbf{Qualitative comparison on custom cinematic prompts.} As \cref{fig:supp_qual_high}, on the cinematic
  prompts of \cref{fig:qual}.}
  \label{fig:supp_qual_cine_high}
\end{figure*}

\Cref{fig:supp_qual_high,fig:supp_qual_cine_high} extend \cref{fig:qual} to two prompt sets: test prompts of
Aesthetic-Train-V2, and a custom set of cinematic prompts that tests generality beyond the test captions. At the same
speed, \abbrv gives the best images among the accelerated methods. Bottleneck Sampling gives smooth, blurry images, and
on several prompts its images come out dark. The other methods often draw the wrong number of objects or distort them.
For a prompt that asks for three mooncakes, they draw one, two, or four, and RALU draws two dogs where the prompt asks
for one. \abbrv draws the right number of objects and keeps the fine detail of full-resolution sampling.

\begin{figure*}[p]
  \centering
  \includegraphics{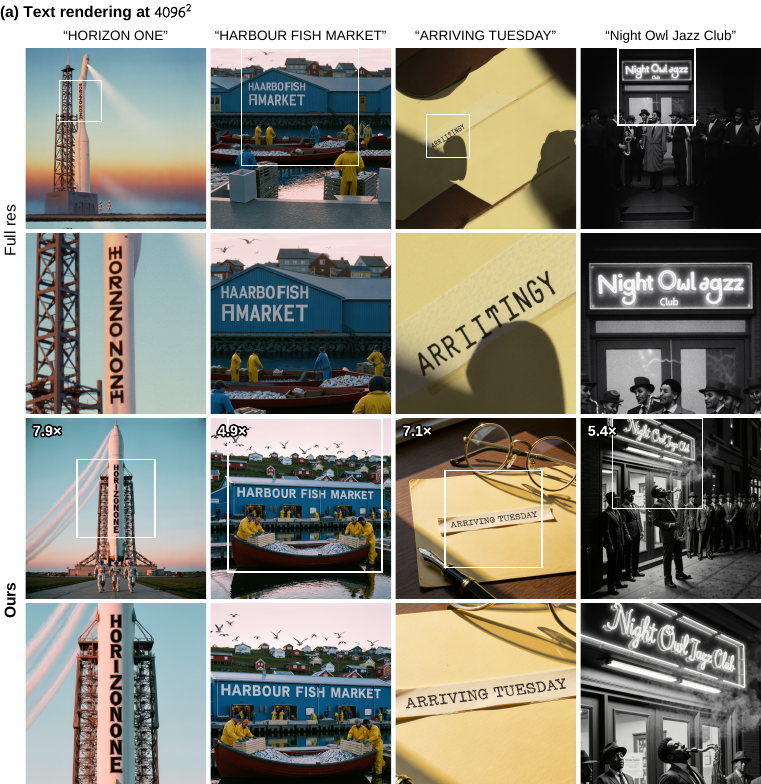}\par\vspace{0.12in}
  \includegraphics{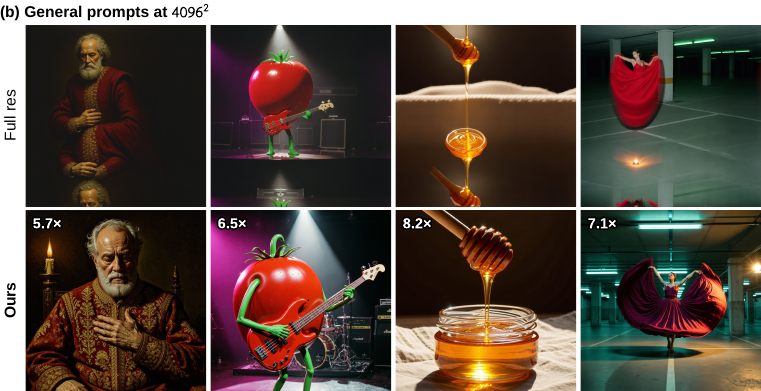}
  \caption{\textbf{Generation beyond the native resolution.} FLUX.2 [klein] 9B~\cite{flux2klein} at $4096^2$, twice its
  native resolution per side, with full-resolution sampling and \abbrv, with the same prompt and initial noise in each
  column. (a)~Prompts that ask for the string above each column. Rows: full resolution, its zoom crop, \abbrv, its zoom
  crop. Each crop shows the image's own text at native pixels, and a white box marks it on the full image. (b)~General
  prompts. Numbers are each image's speedup over full resolution.}
  \label{fig:supp_4k}
\end{figure*}

\noindent\textbf{Beyond the native resolution.}
\Cref{fig:supp_4k} shows FLUX.2 [klein] at $4096^2$, twice its native resolution per side, with full-resolution
sampling and \abbrv on the same prompts and initial noise. Full-resolution sampling starts on the full $4096^2$ latent,
far above the native resolution, and the model lays out the scene poorly. (a)~Text rendering: full-resolution sampling
misspells every string, for example ``HAARBOFISH AMARKET''. \abbrv renders every string correctly. (b)~General prompts:
full-resolution sampling distorts and duplicates objects, stretches their proportions, and washes out the color.
\abbrv gives correct, coherent scenes. It lays out the scene on a smaller latent and grows it to $4096^2$, and it runs
$4.9$ to $8.2\times$ faster.

\begin{figure*}[p]
  \centering
  \includegraphics[width=\textwidth]{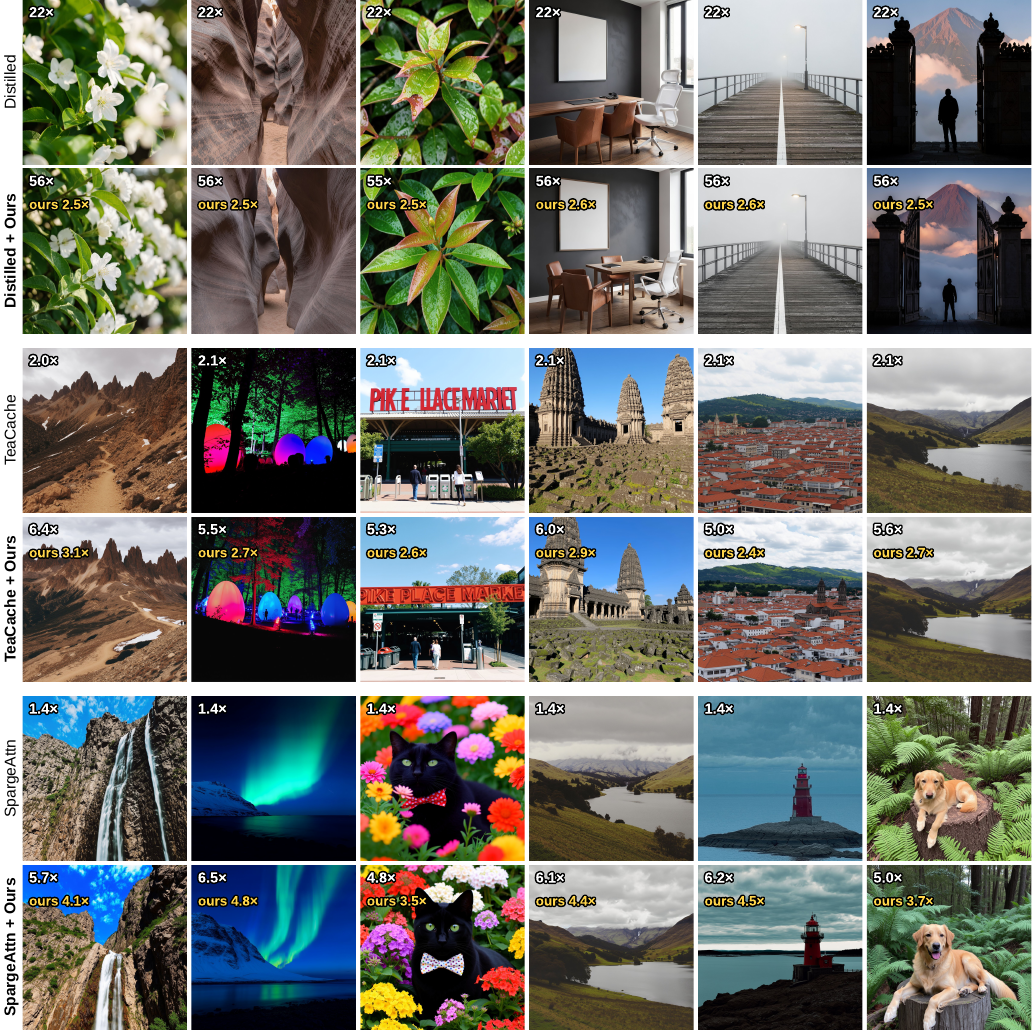}
  \caption{\textbf{\abbrv adds a speedup on top of each acceleration method, with comparable image quality.} As
  \cref{fig:compose}, for more prompts at $2048^2$. Top to bottom: the 4-step distilled FLUX.2 [klein] 9B~\cite{flux2klein},
  TeaCache~\cite{liu2025teacache}, and SpargeAttn~\cite{zhang2025spargeattn}. For each method, the top row shows the method
  alone, and the bottom row adds \abbrv, with the same prompt and initial noise in each column. White: speedup over full
  resolution. Yellow: extra speedup from \abbrv.}
  \label{fig:supp_compose}
\end{figure*}

\noindent\textbf{Combining with other acceleration methods.}
\Cref{fig:supp_compose} extends \cref{fig:compose} to more prompts. We apply \abbrv on top of each method at $2048^2$
without changing it. With comparable image quality, each combination is faster than the method alone: $2.5\times$ for the
4-step distilled FLUX.2 [klein] 9B~\cite{flux2klein}, $2.8\times$ for TeaCache~\cite{liu2025teacache}, and $4.0\times$
for SpargeAttn~\cite{zhang2025spargeattn}.

\clearpage
\section{Extended Video Generation Results}
\label{sec:supp_video}

\subsection{Extended Quantitative Comparisons}
\label{sec:supp_video_quant}

\Cref{tab:supp_video} extends \cref{tab:video} beyond the native resolution of each model and reports every VideoAlign,
DOVER, and VBench score. Wan2.2-TI2V-5B~\cite{wan2025,wan22} runs at its native $704{\times}1280$ and at twice that per
side, $1440{\times}2560$. Self-Forcing~\cite{huang2025selfforcing}, distilled at $480{\times}832$, runs at
$720{\times}1248$ and $1088{\times}1872$. Each block compares full-resolution sampling, two-stage SPEED~\cite{speed}, and
\abbrv on the same prompts and noise.

In every setting, \abbrv is $1.42$ to $1.90\times$ faster than full resolution with comparable video quality. Above the
native resolution, full-resolution sampling starts on the large latent and lays out the scene poorly. \abbrv lays out the
scene on a smaller latent, so on Wan2.2 at $1440{\times}2560$ it scores higher than full resolution. In three of the four
settings, \abbrv also scores higher than SPEED overall, at a similar or higher speed. On Self-Forcing at
$1088{\times}1872$, SPEED scores higher, while \abbrv runs faster ($1.82\times$ against $1.51\times$).

\begin{table*}[!ht]
  \centering
  \small
  \setlength{\tabcolsep}{3pt}
  \resizebox{\textwidth}{!}{%
  \begin{tabular}{cl cccc ccc ccccccc c}
    \toprule
    & & \multicolumn{4}{c}{VideoAlign} & \multicolumn{3}{c}{DOVER} & \multicolumn{7}{c}{VBench} & \\
    \cmidrule(lr){3-6} \cmidrule(lr){7-9} \cmidrule(lr){10-16}
    & Method & VQ$\uparrow$ & MQ$\uparrow$ & TA$\uparrow$ & Overall$\uparrow$
    & Tech.$\uparrow$ & Aes.$\uparrow$ & Overall$\uparrow$
    & Subj.$\uparrow$ & BG$\uparrow$ & Motion$\uparrow$ & Flicker$\uparrow$ & Dyn.$\uparrow$ & Aes.$\uparrow$ & Img.$\uparrow$
    & Spd.$\uparrow$ \\
    \midrule
    \multirow{3}{*}{\rotatebox[origin=c]{90}{\scriptsize\shortstack{Wan2.2\\704p}}}
    & Full res & $-$0.199 & 0.104 & 1.314 & 1.218 & $-$0.0378 & 0.105 & 0.658 & 0.940 & 0.960 & 0.986 & 0.972 & 0.595 & 0.619 & 67.59 & 1.00$\times$ \\
    \cmidrule(l){2-17}
    & SPEED~\cite{speed} ($S{=}2$) & \secondcell{$-$0.192} & \secondcell{0.074} & \bestcell{1.036} & \secondcell{0.918} & \secondcell{$-$0.0441} & \secondcell{0.095} & \secondcell{0.623} & \secondcell{0.927} & \bestcell{0.952} & \bestcell{0.976} & \bestcell{0.962} & \secondcell{0.690} & \bestcell{0.605} & \secondcell{67.77} & 1.40$\times$ \\
    & \textbf{\abbrv} & \bestcell{$-$0.094} & \bestcell{0.228} & \secondcell{1.015} & \bestcell{1.149} & \bestcell{$-$0.0430} & \bestcell{0.101} & \bestcell{0.638} & \bestcell{0.929} & \secondcell{0.950} & \secondcell{0.975} & \secondcell{0.960} & \bestcell{0.705} & \secondcell{0.603} & \bestcell{68.45} & 1.46$\times$ \\
    \midrule
    \multirow{3}{*}{\rotatebox[origin=c]{90}{\scriptsize\shortstack{Wan2.2\\1440p}}}
    & Full res & $-$0.455 & $-$0.310 & 0.586 & $-$0.179 & $-$0.0621 & 0.083 & 0.564 & 0.950 & 0.964 & 0.991 & 0.986 & 0.355 & 0.594 & 63.14 & 1.00$\times$ \\
    \cmidrule(l){2-17}
    & SPEED~\cite{speed} ($S{=}2$) & \secondcell{$-$0.233} & \secondcell{$-$0.265} & \secondcell{1.209} & \secondcell{0.712} & \secondcell{$-$0.0471} & \secondcell{0.116} & \secondcell{0.663} & \bestcell{0.942} & \bestcell{0.960} & \bestcell{0.993} & \bestcell{0.985} & \secondcell{0.605} & \bestcell{0.610} & \secondcell{67.39} & 1.44$\times$ \\
    & \textbf{\abbrv} & \bestcell{$-$0.218} & \bestcell{$-$0.230} & \bestcell{1.227} & \bestcell{0.779} & \bestcell{$-$0.0407} & \bestcell{0.120} & \bestcell{0.684} & \bestcell{0.942} & \secondcell{0.958} & \secondcell{0.992} & \secondcell{0.983} & \bestcell{0.635} & \secondcell{0.608} & \bestcell{68.10} & 1.90$\times$ \\
    \midrule
    \multirow{3}{*}{\rotatebox[origin=c]{90}{\scriptsize\shortstack{SF\\720p}}}
    & Full res & $-$0.163 & $-$0.147 & 1.241 & 0.932 & $-$0.0362 & 0.113 & 0.673 & 0.931 & 0.946 & 0.982 & 0.968 & 0.645 & 0.627 & 69.99 & 1.00$\times$ \\
    \cmidrule(l){2-17}
    & SPEED~\cite{speed} ($S{=}2$) & \secondcell{$-$0.198} & \secondcell{$-$0.283} & \secondcell{1.260} & \secondcell{0.779} & \secondcell{$-$0.0385} & \secondcell{0.109} & \secondcell{0.660} & \bestcell{0.926} & \bestcell{0.944} & \secondcell{0.979} & \secondcell{0.965} & \bestcell{0.690} & \secondcell{0.625} & \secondcell{68.93} & 1.44$\times$ \\
    & \textbf{\abbrv} & \bestcell{$-$0.126} & \bestcell{$-$0.268} & \bestcell{1.283} & \bestcell{0.888} & \bestcell{$-$0.0377} & \bestcell{0.111} & \bestcell{0.666} & \bestcell{0.926} & \secondcell{0.943} & \bestcell{0.980} & \bestcell{0.966} & \secondcell{0.685} & \bestcell{0.628} & \bestcell{69.17} & 1.42$\times$ \\
    \midrule
    \multirow{3}{*}{\rotatebox[origin=c]{90}{\scriptsize\shortstack{SF\\1080p}}}
    & Full res & $-$0.053 & 0.165 & 0.958 & 1.070 & $-$0.0536 & 0.091 & 0.595 & 0.914 & 0.943 & 0.986 & 0.979 & 0.470 & 0.610 & 68.23 & 1.00$\times$ \\
    \cmidrule(l){2-17}
    & SPEED~\cite{speed} ($S{=}2$) & \bestcell{0.155} & \bestcell{0.198} & \bestcell{1.198} & \bestcell{1.552} & \bestcell{$-$0.0572} & \bestcell{0.091} & \bestcell{0.588} & \bestcell{0.917} & \bestcell{0.941} & \bestcell{0.979} & \bestcell{0.969} & \secondcell{0.585} & \bestcell{0.618} & \bestcell{69.39} & 1.51$\times$ \\
    & \textbf{\abbrv} & \secondcell{0.123} & \secondcell{0.036} & \secondcell{1.167} & \secondcell{1.326} & \secondcell{$-$0.0636} & \secondcell{0.073} & \secondcell{0.541} & \secondcell{0.912} & \secondcell{0.938} & \secondcell{0.978} & \bestcell{0.969} & \bestcell{0.605} & \secondcell{0.606} & \secondcell{66.21} & 1.82$\times$ \\
    \bottomrule
  \end{tabular}}
  \caption{\textbf{\abbrv speeds up video generation at both resolutions of each model.} \Cref{tab:video} with two-stage SPEED~\cite{speed}, a
  second, higher resolution per model, and every score, on 200 MovieGenBench prompts~\cite{polyak2024moviegen}, one video each, with the
  same noise in all rows of a resolution. Wan2.2-TI2V-5B~\cite{wan2025,wan22}: 121 frames, 50 steps, at its native
  $704{\times}1280$ and at $1440{\times}2560$, where VBench is computed on $720{\times}1280$ lossless copies of every
  video. Self-Forcing (SF)~\cite{huang2025selfforcing}: 81 frames, 4 steps per chunk, at $720{\times}1248$ and
  $1088{\times}1872$. VideoAlign~\cite{liu2025videoalign}: visual quality (VQ), motion quality (MQ), text alignment (TA),
  and their sum. DOVER~\cite{wu2023dover}: technical, aesthetic, and overall quality. VBench~\cite{huang2024vbench}:
  subject and background consistency, motion smoothness, temporal flickering, dynamic degree, aesthetic quality, and
  imaging quality (0--100). \powtag{bestc}{\textbf{Green}}: best; \powtag{secondc}{\underline{yellow}}: second best among the
  accelerated methods. Spd.: wall-clock
  speedup relative to full-resolution sampling, on one B200. Videos of every block are on the supplemental website.}
  \label{tab:supp_video}
\end{table*}

\subsection{Extended Qualitative Comparisons}
\label{sec:supp_video_qual}

The supplemental website shows the videos of every setting of \cref{tab:supp_video}: full-resolution sampling,
two-stage SPEED~\cite{speed}, and \abbrv side by side, with the same prompt and initial noise, for Wan2.2-TI2V-5B at
$704{\times}1280$ and $1440{\times}2560$ and for Self-Forcing at $720{\times}1248$ and $1088{\times}1872$.

\clearpage

\end{document}